\documentclass{article}
\usepackage{iclr2027_conference, times}
\iclrfinalcopy

\usepackage{amsmath,amsfonts,bm}

\def\eqref#1{equation~\ref{#1}}

\def\1{\bm{1}}

\DeclareMathAlphabet{\mathsfit}{\encodingdefault}{\sfdefault}{m}{sl}
\SetMathAlphabet{\mathsfit}{bold}{\encodingdefault}{\sfdefault}{bx}{n}

\newcommand{\E}{\mathbb{E}}

\newcommand{\KL}{D_{\mathrm{KL}}}

\usepackage{xcolor}
\newcommand{\rev}{}
\usepackage{microtype}
\usepackage{graphicx}
\usepackage{subcaption}
\usepackage{booktabs} 
\usepackage{listings}

\newcommand{\red}[1]{\textcolor{red}{#1}}
\newcommand{\blue}[1]{\textcolor{blue}{#1}}

\usepackage{hyperref}

\usepackage{algorithm}
\usepackage{algorithmic}

\usepackage{amsmath}
\usepackage{amsfonts}
\usepackage{amssymb}
\usepackage{mathtools}
\usepackage{amsthm}

\newcommand{\Prb}{\mathbb{P}}
\newcommand{\BR}{\mathcal{R}}

\usepackage[capitalize,noabbrev]{cleveref}

\theoremstyle{plain}
\newtheorem{theorem}{Theorem}[section]

\newtheorem{proposition}[theorem]{Proposition}
\newtheorem{lemma}[theorem]{Lemma}

\theoremstyle{definition}

\theoremstyle{remark}

\usepackage{wrapfig}
\usepackage[textsize=tiny]{todonotes}

\usepackage{tcolorbox}
\definecolor{darkerlogocolor}{RGB}{20, 0, 145}  
\newtcolorbox{ttcolorbox}[1][]{colframe=darkerlogocolor, colback=darkerlogocolor!4!white, title=#1}

\usepackage[textsize=tiny]{todonotes}
\usepackage{enumitem}

\title{Implicit Thompson Sampling via Imagined Rewards}

\author{
  Filippo Valdettaro\textsuperscript{1},
  I. Shavindra Jayasekera\textsuperscript{1},
  Kelly W. Zhang\textsuperscript{1} \\
  \textbf{A. Aldo Faisal\textsuperscript{1,2},
  Yingzhen Li\textsuperscript{1,3}} \\
  \textsuperscript{1}Imperial College London
  \textsuperscript{2}University of Bayreuth
  \textsuperscript{3}Nanyang Technological University\\
}

\begin{document}

\maketitle

\begin{abstract}
Thompson sampling (TS) is an efficient algorithm for addressing the exploration-exploitation trade-off in sequential decision-making. However, its application to modern auto-regressive predictive models (e.g., LLMs and TabPFN) is limited, since it requires sampling from the posterior of an \emph{explicit} Bayesian model. 
To address this challenge, we propose Imagined Reward Thompson Sampling (IRTS) as a family of TS-style algorithms, based on the insight that in-context learning with autoregressive models provides predictive inference for an \emph{implicitly defined} Bayesian model. IRTS uses autoregressive models to sample $\tau$ \emph{imagined rewards} autoregressively per action, and acts greedily w.r.t.~either their averaged rewards (IRTS-A), or the predictive mean reward conditioned on the observed and imagined rewards (IRTS-C). We provide a regret analysis and prove that IRTS-A and IRTS-C \rev{construct posterior mean reward sample estimates with variance respectively above and below that of TS}, where both algorithms approach TS when $\tau \rightarrow \infty$. With finite $\tau$, IRTS-A \rev{can} over-explore due to over-estimation of posterior uncertainty, while IRTS-C \rev{can} under-explore by interpolating between greedy and TS. Experiments across multi-armed and contextual bandits, with analytic, TabPFN and LLM-based in-context learners, demonstrate \rev{the applicability of IRTS to} TS-style exploration with implicitly-defined Bayesian models.

\end{abstract}

\section{Introduction}

Sequential decision-making under uncertainty has long been studied through the lens of Bayesian inference, where the learner maintains a posterior distribution over a latent parameter and uses it to balance exploration and exploitation \citep{lattimore2020banditalgos}. 
This framework underpins provably efficient algorithms, most notably Thompson Sampling (TS) \citep{thompson1933likelihood, daniel2018tutorial}. However, this paradigm is challenging to reconcile with large modern machine learning architectures, where explicit posterior inference is often intractable \citep{riquelme2018banditshowdown}.
In fact, the remarkable expressivity of foundation models such as LLMs \citep{brown2020language} and prior-fitted networks \citep{muller2021transformers, tabpfn}, together with their ability to learn \emph{in-context} -- that is, by conditioning on new data without retraining -- makes them uniquely promising as flexible models for sequential decision-making. Indeed, prior work has considered in-context decision-making tasks, where simple instruction-based approaches fail \citep{krishnamurthy2024can,nie2024evolve}, again showing the need for efficient exploration in this setting.
On the other hand, recent work argues that predictions from such in-context learners can be interpreted as arising from an \emph{implicitly defined} Bayesian model, with their predictive distributions corresponding to a marginalisation over implicitly defined latent parameters \citep{xie2021bayesianllms, chlon2025bayesianllms, falck2024context, ye2024exchangeable}. To this end, we ask the following research question: 
\begin{center}
    \emph{Can we exploit the implicit Bayesian model to develop a computationally tractable, \\ \rev{TS-style} exploration algorithm for in-context decision-making?} 
\end{center}

\begin{figure}[t]
    \centering
    \includegraphics[width=0.8\linewidth]{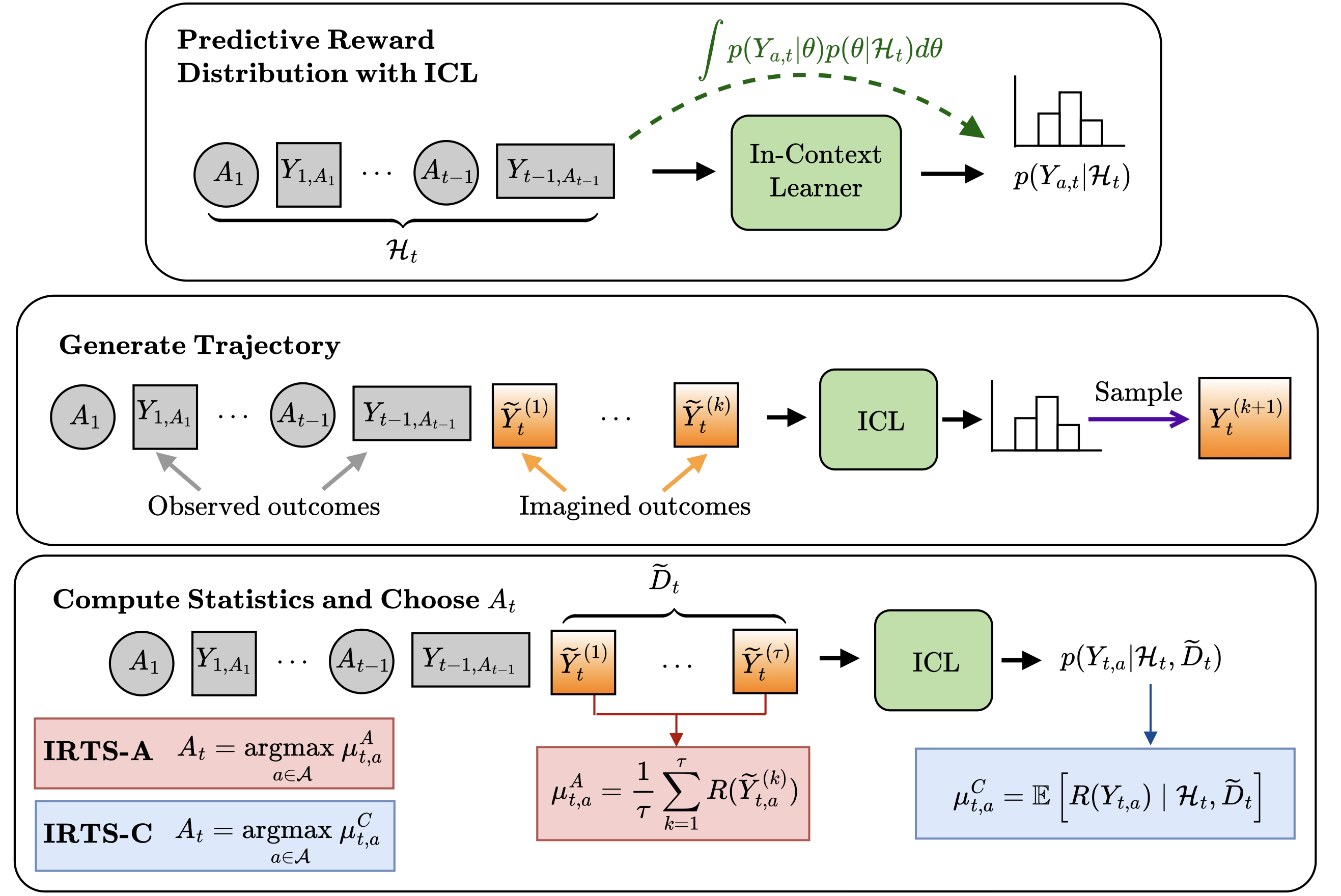}
    \caption{Overview of IRTS framework. (Top):
    An in-context learner predicts a reward distribution given an arm and
    the observed history \(\mathcal H_{t}\). Under exchangeability, this
    corresponds to predictive inference in an implicit Bayesian model.
    (Middle): IRTS autoregressively generates one shared synthetic dataset
    \(\widetilde D_t\), appending each imagined arm-outcome pair before
    drawing the next; the block contains \(\tau\) imagined rewards for
    each arm. (Bottom): IRTS-A scores each arm by its empirical mean
    reward, while IRTS-C uses the conditional mean reward given the complete observed
    and synthetic history. The arm with the largest score is selected.}
    \label{fig:explanatory_figure}
    \vspace{-1em}
\end{figure} 

We show an affirmative answer, by proposing Imagined Reward Thompson Sampling (IRTS), a framework that employs a finite \emph{imagined-reward} sampling budget compared to TS. Here imagined rewards are sampled autoregressively conditioned on observed history. In the limit of infinitely many imagined rewards, this scheme recovers a policy identical to that derived from TS \citep{fong2023martingale, ng2025tabmgp,bvr,kelly}. 
For computational tractability, we introduce two practical algorithms, IRTS-A and IRTS-C, each with its own distinct exploration-exploitation profile induced by the finiteness of the imagined reward trajectory samples: IRTS-A acts greedily with respect to the empirical \emph{average reward} of the imagined outcomes, \rev{yielding approximate posterior mean reward samples with \emph{greater} variance} compared to TS, whereas IRTS-C acts greedily with respect to the model's conditional mean given the imagined and observed outcomes, \rev{yielding approximate posterior mean reward samples with \emph{lower} variance than that of TS}.

In summary, our contributions are:
\begin{enumerate}[leftmargin=*]
    \item Two finite-compute approximate TS algorithms, IRTS-A and IRTS-C, that operate purely through a predictive distribution and require no access to a parameter posterior;
    \item A Bayesian regret analysis and variance characterisations for both algorithms showing the two methods bracket exact TS from above and below in exploration. Our results also unify and clarify the theoretical standing of related recent work \citep{sun2025tsllm, bvr};
    \item Experiments across multi-armed and contextual bandits, with analytic, TabPFN and LLM-based in-context learners that demonstrate that \rev{IRTS extends TS-style} exploration to implicit Bayesian models including modern foundation models. \rev{With the TabPFN and LLM experiments, we investigate the performance of IRTS in settings where the assumptions necessary for the theoretical analysis no longer hold exactly.}
\end{enumerate}

\section{Background}
\label{sec:background}

\textbf{Bayesian bandits.}
We consider a stochastic multi-armed bandit (MAB) with \(K\geq2\) arms,
indexed by \([K]=\{1,\ldots,K\}\) \citep{lattimore2020banditalgos}.
The unknown environment parameter is drawn once from a prior,
\(\theta^\star\sim\pi\). Each round has an outcome vector
\[
    Y_t=(Y_{t,a})_{a\in[K]}\in\mathcal Y^K.
\]
Conditional on \(\theta^\star=\theta\), the sequence
\((Y_t)_{t\geq1}\) is i.i.d. with joint outcome density
\(p_Y(\,\cdot\mid\theta)\), and \(p_{Y_a}(\,\cdot\mid\theta)\) denotes
its arm-\(a\) marginal. The agent associates each outcome
\(y\in\mathcal Y\) with a reward through a fixed, known map
\(R:\mathcal Y\to\mathbb R\). The mean reward of arm \(a\) is
\[
    \mu_a(\theta)
    =
    \int_{\mathcal Y}R(y)p_{Y_a}(y\mid\theta)\,dy.
\]
For the Bayesian regret bounds in Section~\ref{sec:methods}, we assume
\(R(Y_{t,a})\in[0,1]\) almost surely for every arm.
The coordinates of \(Y_t\), and hence the arm outcomes and means, may be
dependent; only independence across rounds conditional on
\(\theta^\star\) is assumed.
Let
\[
\mu^\star(\theta)=\max_{a\in[K]}\mu_a(\theta),
\qquad
A^\star\in\arg\max_{a\in[K]}\mu_a(\theta^\star),
\]
where a fixed rule is used to break ties.
At round \(t=1,\ldots,T\), the learner selects \(A_t\in[K]\) and observes
\(Y_{t,A_t}\), receiving reward \(R(Y_{t,A_t})\). The parameter posterior given history before round \(t\) is
\[
\pi_t(\theta^\star)
=
p(\theta^\star\mid\mathcal H_{t}), \quad \mathcal H_{t}
=
(A_1,Y_{1,A_1},\ldots,A_{t-1},Y_{t-1,A_{t-1}}),
\qquad \mathcal H_1=\varnothing.
\]
Following the information-theoretic convention of
\citet{russo2016information}, the Bayesian regret through time \(T\) is
\begin{equation}
\BR(T)
:=
\E\left[
    \sum_{t=1}^T
    \left(
        R(Y_{t,A^\star})-R(Y_{t,A_t})
    \right)
\right]
=
\E\left[
    \sum_{t=1}^T
    \left(
        \mu^\star(\theta^\star)-\mu_{A_t}(\theta^\star)
    \right)
\right].
\label{eq:bayes-regret}
\end{equation}

\textbf{Contextual bandits.}
Contextual bandit augments the MAB task with state information.
At each timestep \(t\), the learner first observes a context \(X_t \in \mathcal{X}\) sampled from a context distribution $\rho$, then chooses an action \(A_t \in [K]\), observes \(Y_{t,A_t}\), and receives reward \(R(Y_{t,A_t})\).
The expected reward of action \(a\) now depends on the context, with
\[
    \mu_a(x;\theta)
    =
    \E[R(Y_{t,a})\mid X_t=x,\theta^\star=\theta].
\]
Accordingly, the optimal value is
\(\mu^\star(x;\theta)=\max_{a\in[K]}\mu_a(x;\theta)\), and regret is
defined relative to the best action for the observed context.

\textbf{Thompson Sampling (TS).}
TS is a popular heuristic strategy for balancing exploration/exploitation, which acts greedily with respect to posterior samples.
At each round \(t\), the learner samples
\(\theta_t\sim\pi_t\) and acts greedily with respect to this draw,
choosing an arm that maximises \(\mu_a(\theta_t)\). This is summarised in
Algorithm \ref{alg:thompson_sampling}.
TS is also known as `probability-matching', as this induces a policy that picks an action with probability equal to the probability of it being the optimal action under the Bayesian model \citep{russo2016information}.
A key theoretical property of TS is that it has provably optimal asymptotic regret, thus efficiently balancing exploration and exploitation \citep{agrawal2017near}.


\textbf{Implicit Bayesian Models and Sequential Sampling.} 
Throughout this work, we are concerned with \emph{in-context} learners.
For our purposes, these are models that provide a predictive distribution $p(z_{n+1}\mid\mathcal{D})$ given observations $\mathcal{D}=\{z_i\}_{i=1}^n$ without further retraining.
This kind of in-context predictive behaviour can be observed in some flexible foundation models, such as LLMs and prior-fitted networks.
There is a growing body of work \citep{xie2021bayesianllms, muller2021transformers, ye2024exchangeable} that argues that, under certain assumptions, these models' predictive distributions can be interpreted as arising from some underlying, implicitly defined Bayesian model.
In particular, if the predictions satisfy infinite exchangeability, that is $
p(z_{\sigma(1)}, \ldots, z_{\sigma(n)}) = p(z_1, \ldots, z_n)
$
for any permutation $\sigma$ and any $n\in\mathbb{N}^+$, then by de Finetti’s theorem \citep{definetti} there exists an underlying latent parameter $\theta$, with a prior $p(\theta)$ and likelihood $p(z_i\mid \theta)$ such that
$
p(z_{1:n}) = \int \prod_{i=1}^{n} p(z_i\mid \theta) p(\theta) d\theta.
$
We refer to models that admit such a factorisation as having an \emph{implicit} Bayesian model even if the distribution over $\theta$ is never directly accessible or defined.

While the existence of such a model can be guaranteed under these assumptions, we do not have direct access to it from the in-context learner, as in this framework the latter only provides the marginalised predictive distribution over observations, i.e. $p_Y(y\mid\mathcal{D})$ rather than the full posterior distribution $p(\theta\mid\mathcal{D})$. For this reason, we do not assume access to posterior distribution samples or even a definition of the Bayesian model, but instead only assume access to the predictive distribution.

The following result establishes the equivalence of latent-variable and autoregressive sampling.
\begin{proposition}[Equivalence of latent-variable and autoregressive sampling]
\label{prop:equivalence}
Let $\theta \sim p(\theta)$, and assume $z_{1:n}$ are conditionally i.i.d.~when conditioned on $\theta$. Then the following methods for sampling $z_{1:n}$ from $ p(z_{1:n}) = \int p(\theta)\prod_{i=1}^n p(z_i \mid \theta)\, d\theta$ are equivalent (in distribution):
\vspace{-1em}
\begin{enumerate}[leftmargin=*,noitemsep]
    \item (Latent-variable sampling) Sample $\theta \sim p(\theta)$, then sample $z_i \overset{iid}{\sim} p(\cdot \mid \theta)$ for $i=1,\dots,n$;
    \item (Autoregressive sampling) Sample sequentially $z_i \sim p(\cdot \mid z_{1:i-1})$ for $i = 1, \dots, n$. 
\end{enumerate}
\end{proposition}
See Appendix \ref{app:equivalence-proof} for a proof. Autoregressive sampling can be implemented in practice in the in-context learning setting to enable us to obtain joint predictive posterior samples from implicit Bayesian models, while latent-variable sampling provides a convenient tool for our theoretical analysis.

\section{Algorithms and theoretical results}
\label{sec:methods}

\begin{figure}[t]
\vspace{-1.5em}
\scalebox{0.92}{
\begin{minipage}{0.45\textwidth}
\begin{algorithm}[H]
\caption{Thompson Sampling}
\label{alg:thompson_sampling}
\begin{algorithmic}[1]
\REQUIRE Arms \([K]\), horizon \(T\)
\FOR{\(t=1,\ldots,T\)}
    \STATE \(\mathcal H_{t} \leftarrow (A_1,Y_{1,A_1},\cdots,A_{t-1},Y_{A_{t-1}})\)
    \STATE Draw \(\theta_t\sim\pi_t\)
    \STATE
    \STATE
    \STATE
    \FOR{\(a = 1,\cdots,K\)}
    \STATE \(\mu_a(\theta_t)\leftarrow \E[R(Y_{t,a})\mid\theta_t]\)
    \STATE
    \STATE
    \ENDFOR
    \STATE \(A_t\in\arg\max_{a\in[K]}\mu_a(\theta_t)\)
    \STATE Play \(A_t\) and observe \(Y_{t,A_t}\)
\ENDFOR
\end{algorithmic}
\end{algorithm}
\end{minipage}
\hspace{1em}
\begin{minipage}{0.63\textwidth}
\begin{algorithm}[H]
\caption{IRTS-\textcolor{red}{A}/\textcolor{blue}{C}}
\label{alg:predictive_sampling}
\begin{algorithmic}[1]
\REQUIRE Arms \([K]\), horizon \(T\), budget \(\tau\), mode
    \(M\in\{\textcolor{red}{A},\textcolor{blue}{C}\}\)
\FOR{\(t=1,\ldots,T\)}
    \STATE \(\mathcal H_{t} \leftarrow (A_1,Y_{1,A_1},\cdots,A_{t-1},Y_{A_{t-1}})\), \(\widetilde D_t\leftarrow\varnothing\)
    \FOR{\(i=1,\ldots,\tau\)}
        \STATE
        \(\widetilde Y_t^{(i)}
        \leftarrow
        \bigl(\widetilde Y_{t,a}^{(i)}\bigr)_{a\in[K]}
        \sim
        p_Y\!\left(
            \,\cdot\mid
            \mathcal H_{t},\widetilde D_t
        \right)
        \)
        \STATE
        \(\widetilde D_t\leftarrow
        \widetilde D_t\cup\{\widetilde Y_t^{(i)}\}\)
    \ENDFOR
    \FOR{\(a=1,\ldots,K\)}
        \STATE if \(M=\textcolor{red}{A}\):
        \red{\(\widehat\mu^A_{t,a}\leftarrow
        \tau^{-1}\sum_{i=1}^\tau
        R(\widetilde Y_{t,a}^{(i)})\)}
        \STATE if \(M=\textcolor{blue}{C}\):
        \blue{\(\widehat\mu^C_{t,a}\leftarrow
        \E[R(Y_{t,a})\mid
        \mathcal H_{t},\widetilde D_t]\)}
    \ENDFOR
    \STATE \(A_t\in\arg\max_{a\in[K]}\widehat\mu^M_{t,a}\)
    \STATE Play \(A_t\) and observe \(Y_{t,A_t}\)
\ENDFOR
\end{algorithmic}
\end{algorithm}
\end{minipage}
}
\vspace{-1em}
\end{figure}

We take inspiration from the fact that uncertainty about an implicit
Bayesian model can be reduced by conditioning on a sufficiently long
sequence of observations. At round \(t\), IRTS generates a
block of \(K\tau\) imagined outcomes, containing \(\tau\)
outcomes for each arm. The block is sampled autoregressively: every newly
imagined action-outcome vector pair is appended to the synthetic dataset
\(\widetilde D_t\) before the next outcome is drawn.
By Proposition~\ref{prop:equivalence}, this autoregressive generation is equivalent to first drawing one
\(\theta_t\sim\pi_t\) and then drawing $\tau$ independent ``imagined'' outcomes conditioned on \(\theta_t\),
\[
    \widetilde Y_{t}^{(1)},\ldots,\widetilde Y_{t}^{(\tau)} 
    \sim p_{Y}(\cdot\mid\theta_t).
\]
From the synthetic observations, it is then possible to infer an approximation to the usual TS score $\E[R(Y_{t})\mid \theta_t]$ used to carry out action selection.
We propose two IRTS variants that construct this approximation in two different ways:
\begin{itemize}[noitemsep]
    \item IRTS-A takes the empirical \emph{average reward} of the
    imagined outcomes,
    \begin{equation}
        \widehat\mu^A_{t,a}
        =
        \frac{1}{\tau}\sum_{i=1}^\tau
        R(\widetilde Y_{t,a}^{(i)}).
        \label{eq:irtsa-score}
    \end{equation}
    \item IRTS-C takes the \emph{conditional mean reward} given the
    observed history and the complete synthetic dataset $\tilde{D}_t = \{ \widetilde Y_{t}^{(1)},\ldots,\widetilde Y_{t}^{(\tau)} \}$,
    \begin{equation}
        \widehat\mu^C_{t,a}
        =
        \E\left[
            R(Y_{t,a})
            \,\middle|\,
            \mathcal H_{t},\widetilde D_t
        \right].
        \label{eq:irtsc-score}
    \end{equation}
\end{itemize}
In \eqref{eq:irtsc-score}, the expectation is taken under the model's
posterior-predictive continuation after treating \(\widetilde D_t\) as
additional data.
The selected arm is
\(A_t\in\arg\max_{a\in[K]}\widehat\mu^M_{t,a}\), for method
\(M\in\{A,C\}\), using a fixed tie-breaking rule.
Intuitively, with large enough $\tau$, both variants of IRTS would recover the reward of the true posterior sample $\E[R(Y_{t,a})\mid \theta_t]$ to a high degree of confidence, thus approximating TS without ever requiring an explicit posterior sample. 


We remark that IRTS can be interpreted as a finite-compute adaptation of Algorithm 1 in \cite{bvr}, which is shown to be equivalent to exact TS when $\tau = \infty$.
In addition, IRTS-A with $\tau=1$ corresponds to the recently proposed TS-LLM algorithm \citep{sun2025tsllm}. Despite the increasing interest in predictive versions of TS \citep{cai2024active, kelly, tan2026pfnts}, to the best of our knowledge there is no analysis on the effect that finite synthetic data generation has on these algorithm.
For the analogous contextual version of the IRTS-A and IRTS-C algorithms, see Appendix \ref{app:contextual_algorithm}.

\subsection{Theoretical results on Bayesian regret}

We first compare the distributions of the IRTS scores with the posterior
mean samples used by exact TS. Proofs of the following results are in
Appendix~\ref{app:proofs-bayes}.

\begin{lemma}[IRTS-A variance]
\label{lemma:em-var}
Let \(\theta_t\sim\pi_t\), and define $\sigma_a^2(\theta)=\operatorname{Var}_{Y\sim p_{Y_a}(\cdot\mid\theta)}(R(Y)).$
Then
\begin{align}
    \E[\widehat\mu^A_{t,a}\mid\mathcal H_{t}]
    =
    \E[\mu_a(\theta_t)\mid\mathcal H_{t}], \quad
    \operatorname{Var}(\widehat\mu^A_{t,a}\mid\mathcal H_{t})
    =
    \operatorname{Var}(\mu_a(\theta_t)\mid\mathcal H_{t})
    +
    \frac{1}{\tau}
    \E[\sigma_a^2(\theta_t)\mid\mathcal H_{t}].
\end{align}
\end{lemma}

\vspace{-0.8em}
Note that $\operatorname{Var}(\mu_a(\theta_t)\mid \mathcal{H}_t)$ is the variance of exact TS posterior mean samples. Thus IRTS-A uses scores with the same mean and at least as much conditional variance as exact TS, and the inequality is strict in general stochastic settings where $\E[\sigma_a^2(\theta_t)\mid\mathcal H_{t}]>0$.

\begin{lemma}[IRTS-C variance]
\label{lemma:cm-var}
Under the same notation,
\begin{equation}
    \E[\widehat\mu^C_{t,a}\mid\mathcal H_{t}]
    =
    \E[\mu_a(\theta_t)\mid\mathcal H_{t}], \quad
    \operatorname{Var}(\widehat\mu^C_{t,a}\mid\mathcal H_{t})
    \leq
    \operatorname{Var}(\mu_a(\theta_t)\mid\mathcal H_{t}).
\end{equation}
Moreover, the conditional variance of \(\widehat\mu^C_{t,a}\) given $\mathcal{H}_t$ is nondecreasing in
\(\tau\).
\end{lemma}

The variance analyses show that IRTS-A/C \rev{yields score with greater/smaller variance} when compared with exact TS.
\rev{In Appendix \ref{app:linearregret} we show that both IRTS variants can incur linear regret. However, this excess regret can be bounded in terms of $\tau$.}
\rev{In all regret bounds, we assume a well-specified model: the learner's predictive distribution is exactly the true posterior predictive under the environment prior $\pi$ and likelihood $p_Y(\cdot\mid\theta)$.} We use $I(X;Y)$ to denote the mutual information of random variables $X$ and $Y$.
\begin{theorem}[Bayesian regret of IRTS-A]
\label{thm:irtsa-regret}
The Bayesian regret of IRTS-A is upper bounded by
\begin{equation}
    \BR(T)
    \leq
     T\sqrt{\frac{\log K}{2\tau}}
     +
    \sqrt{\frac{KT\log K}{2}}
   .
    \label{eq:irtsa-regret}
\end{equation}
\end{theorem}

\begin{theorem}[Bayesian regret of IRTS-C]
\label{thm:irtsc-regret}
The Bayesian regret of IRTS-C is upper bounded by
\begin{equation}
    \BR(T)
    \leq
    T\sqrt{\frac{\log K}{2\tau}}
    +
    \sqrt{\frac{KT}{2}I(\theta^\star;\mathcal{H}_{T+1})}.
    \label{eq:irtsc-regret}
\end{equation}

\end{theorem}
\begin{theorem}[Bayesian regret of IRTS for contextual bandits.] The Bayesian regret of both IRTS-A and IRTS-C for contextual bandits with i.i.d. contexts sampled each round is upper bounded by    
    \begin{equation}
    \BR(T)
    \leq
    T\sqrt{\frac{\log K}{2\tau}}
    +
    \sqrt{\frac{KT}{2}I(\theta^\star;\mathcal{H}_{T+1})}.
    \label{eq:irts-contextual}
\end{equation}
\label{thm:irts-contextual}
\end{theorem}

\vspace{-1.5em}
The bounds separate two cost terms. The first term is due to the approximation error of a
finite imagined-reward block and vanishes as \(\tau\to\infty\). The second term
scales like the usual exact TS $\sqrt{T}$ regret \citep{russo2016information, neu2022lifting}.
The difference in the $\sqrt{T}$ coefficient between IRTS-A and IRTS-C is due to the fact that the score for IRTS-C is not conditionally independent of the history given $\theta_t$, thus requiring a slightly different proof strategy.
The IRTS-C and contextual sublinear bound contributions are consistent with information-theoretic analyses, where the same $\sqrt{T}$ coefficient is recovered as in \cite{neu2022lifting}.
$I(\theta^*|\mathcal{H}_{T+1})$ can be bound by $H(A^\star)+H(\theta^\star\mid A^\star)$ if \(\theta^\star\) is discrete with finite Shannon entropy.
For continuous $\theta^*$, suitable regularity and boundedness assumptions yield a useful $I(\theta^*;\mathcal{H}_{T+1})=O(\log T)$ bound, as is discussed in detail in \cite{neu2022lifting}.

Together with Lemmas~\ref{lemma:em-var} and \ref{lemma:cm-var}, these
results support the following interpretation.
\begin{itemize}[leftmargin=*]
    \item IRTS-A uses noisier scores than exact TS and can over-explore.
    At \(\tau=1\), its score includes both epistemic uncertainty and
    irreducible reward noise. This is consistent with the TS-LLM algorithm in \citep{sun2025tsllm} requiring heuristic sampling temperature varying throughout an episode to tune exploration, as it corresponds to IRTS-A with $\tau=1$.
    \item IRTS-C interpolates between greedy $(\tau=0)$ and exact TS $(\tau=\infty)$ policies, where for finite $\tau \geq 1$, \rev{we obtain a version of TS with score variances that interpolate between greedy and exact TS.}
\end{itemize}
\rev{Score variability has been used to control exploration, with increased sampling variance encouraging exploration in particular settings \citep{empiricalts, zhu2026adaptive}. This motivates the heuristic expectation that IRTS-A may explore more than TS and IRTS-C less. However, the score variance ordering alone does not establish a universal ordering of exploration as measured, for example, by the probability of selecting a non-greedy action.}
In practice TS can over-explore \citep{jin2023thompson, wang2005tsoverexplore}, so we expect IRTS-C \rev{may be advantageous in such settings}.

\section{Related work}

\textbf{Thompson sampling.} Thompson sampling (TS) balances exploration and exploitation by choosing actions according to the probability that they are optimal given the observed data so far \citep{thompson1933likelihood, lattimore2020banditalgos, russo2016information}. This leads to asymptotically provably optimal regret under certain assumptions \citep{LAI19854, agrawal2017near}, making the TS heuristic a powerful principle that immediately generalises to the contextual setting \citep{neu2022lifting}. Empirically, TS shows strong performance compared to other exploration heuristics, such as UCB and epsilon-greedy \citep{empiricalts}. 

A drawback of traditional Thompson sampling is its reliance on a manually specified Bayesian model and having access to posterior samples \cite{priorsensitivity}. Due to its strong empirical performance, extending its applicability beyond simple Bayesian models has been a major line of work.
Some of the contexts in which analysis of TS has been extended to have been TS with neural approximation \citep{zhang2021neural, riquelme2018banditshowdown}, approximate inference \citep{phan2019approximatethompson} and misspecified models \citep{jaiswal2023fractional}. In particular, \cite{riquelme2018banditshowdown} evaluate a range of Bayesian deep learning methods on contextual bandit problems and highlight the necessity for robust online uncertainty estimation.
\rev{Beyond approaches that retain an explicit parametric form for inference, there is growing interest in TS-style methods based on predictive distributions. \citet{wen2021predictions} analyse an approximate TS algorithm that generates imagined outcomes before resampling latent reward parameters, and conjecture a similar regret bound for the empirical-mean rule corresponding to IRTS-A, which avoids this resampling step. Our regret analysis shares the auxiliary-target information-theoretic framework used there and establishes such a bound under an exact posterior predictive for bounded rewards. Predictive sampling has also been developed for non-stationary bandits \citep{bvr}, with its finite-rollout truncation corresponding to IRTS-C in the stationary setting, while \citet{kelly} study posterior sampling through generation of missing outcomes in meta-contextual bandits. Our work builds on these approaches by characterising how finite imagination budgets, required for practical implementation, affect score variance and regret.}

\textbf{In-context bandits.} A recent line of work seeks to use foundation models' rich prior knowledge and in-context capabilities to drive online decision-making.
In particular, there is increasing interest in empirical evaluation of LLMs as in-context decision-makers.
One line of research involves structuring the prompt with instructions, asking the LLM to pick the next action \citep{song2025reward, nie2024evolve, lim2025textbandit, dueling}
The other uses LLMs to make predictions about outcomes, and decision-making is carried out on top of these predictions \citep{sun2025tsllm, diagnostic}.
Beyond LLMs, in-context decision-making has been investigated with pretrained architectures \citep{lee2023supervisedicrl, laskin2022context}. \rev{In particular, \citet{lee2023supervisedicrl} train models to predict optimal actions, enabling direct in-context posterior sampling over actions. IRTS is attractive when an off-the-shelf outcome predictor is already available, avoiding additional decision-specific training and the associated need for optimal-action labels. The trade-off is decision-time computation: IRTS generates imagined outcomes, whereas a suitably pretrained DPT samples an action directly.
\citet{tan2026pfnts} address the same challenge of obtaining TS-style decisions from PFN predictive distributions, using a Gaussian approximation to the mean-reward posterior under predictive CLT assumptions. IRTS instead constructs reward estimates through finite imagined rollouts.}

\textbf{Foundation models as Bayesian predictors.} The necessity to specify a prior-likelihood pair and the computational difficulties in finding the corresponding posterior limit their scalability. A complementary view that has recently become popular is that of Bayesian predictive inference (BPI) \citep{fortini2025bpi}.
In this framework, the Bayesian model is not explicitly defined in terms of prior and likelihood, but rather inferred from a model's predictive distribution.
In a foundation model context predictive distributions are readily available, for example with LLMs \citep{requeima2024llmprocesses} or prior fitted networks \citep{tabpfn}, whereas explicit parametric forms may be unavailable.
BPI allows us to extend Bayesian reasoning and uncertainty quantification to these models \citep{fong2023martingale, jayasekera2025variational, xie2021bayesianllms}.
We leverage the idea of using the predictive distribution as a proxy for the internal Bayesian model as foundation for our work.

\section{Experiments}
We empirically evaluate the exploration efficiency of IRTS-A/C on (1) analytic bandit cases, where we focus on comparing with exact TS, as well as in-context (contextual) bandits with (2) TabPFN and (3) LLM models. When exact TS is inapplicable, we consider alternative baselines such as TS with a linear model in TabPFN experiments, and an instruction baseline in LLM tasks following \citet{krishnamurthy2024can}. Further experimental settings and results are available in Appendix \ref{app:further_results}.

\subsection{Analytic models}
\label{sec:experiments-analytic}
We consider a range of Bayesian bandit environments and models where both the posterior predictive and posterior distribution itself are available in closed-forms. This allows us to compare IRTS-A/C with exact TS and characterise empirically their exploration behaviour. 
Specifically, we simulate three MAB tasks , \textbf{Bernoulli}, \textbf{Gaussian}, \textbf{Mismatch}, and one contextual bandit task, \textbf{Contextual}, where they all have \(K=5\) arms, and their environment and model assumptions are listed below.
In these experiments the outcomes are scalar and \(R(y)=y\), so outcome and reward values coincide.
We evaluate IRTS-A/C for \(\tau\in\{1,5,10\}\), with greedy (w.r.t.~the predictive mean reward conditioned on \(\mathcal H_{t}\), equivalent to \(\tau=0\)) and exact TS as baselines. Each algorithm is evaluated across 100 seeds, with each episode lasting one million steps. See Table~\ref{tab:analytic-setup} for a summary.
%

\begin{table}[h]
    \vspace{-0.5em}
    \centering
    \caption{Summary of analytic bandit environments and models\label{tab:analytic-setup}}
    \footnotesize
    \begin{tabular}{ccc}
        \toprule
        \textbf{Task} & \textbf{Environment} & \textbf{Model} \\
        \midrule
        \textbf{Bernoulli}
            & \(Y_{t,a}\sim\text{Bern}(\theta_a),\
            \theta_a\sim\text{Beta}(1,1)\)
            & No Model Mismatch \\[6pt]
        \textbf{Gaussian}
            & \(Y_{t,a}\sim\mathcal{N}(\theta_a,1),\
            \theta_a\sim\mathcal{N}(0,1)\)
            & No Model Mismatch \\[6pt]
        \textbf{Mismatch}
            & \(Y_{t,a}\sim\text{Bern}(\theta_a),\
            \theta_a\sim\text{Beta}(1,1)\)
            & \(Y_{t,a}\sim\mathcal{N}(\theta_a,1),\
            \theta_a\sim\mathcal{N}(0,1)\) \\[6pt]
        \textbf{Contextual}
            & \(\theta_a\sim\mathcal{N}(\mathbf{0},\mathbf{I}),\
            \theta_a^{(0)}\sim\mathcal{N}(0,1),\
            X\sim\mathcal{N}(\mathbf{0},\mathbf{I})\)
            & No Model Mismatch \\
        
            & \(Y_{t,a}\mid X_t\sim
            \mathcal{N}(\theta_a^\top X_t+\theta_a^{(0)},1)\)
            \qquad (\(X_t\in\mathbb{R}^5\))
            & \\
        \bottomrule
    \end{tabular}
    \vspace{-0.5em}
\end{table}


\begin{figure}[t]
    \centering
    \includegraphics[width=1\linewidth]{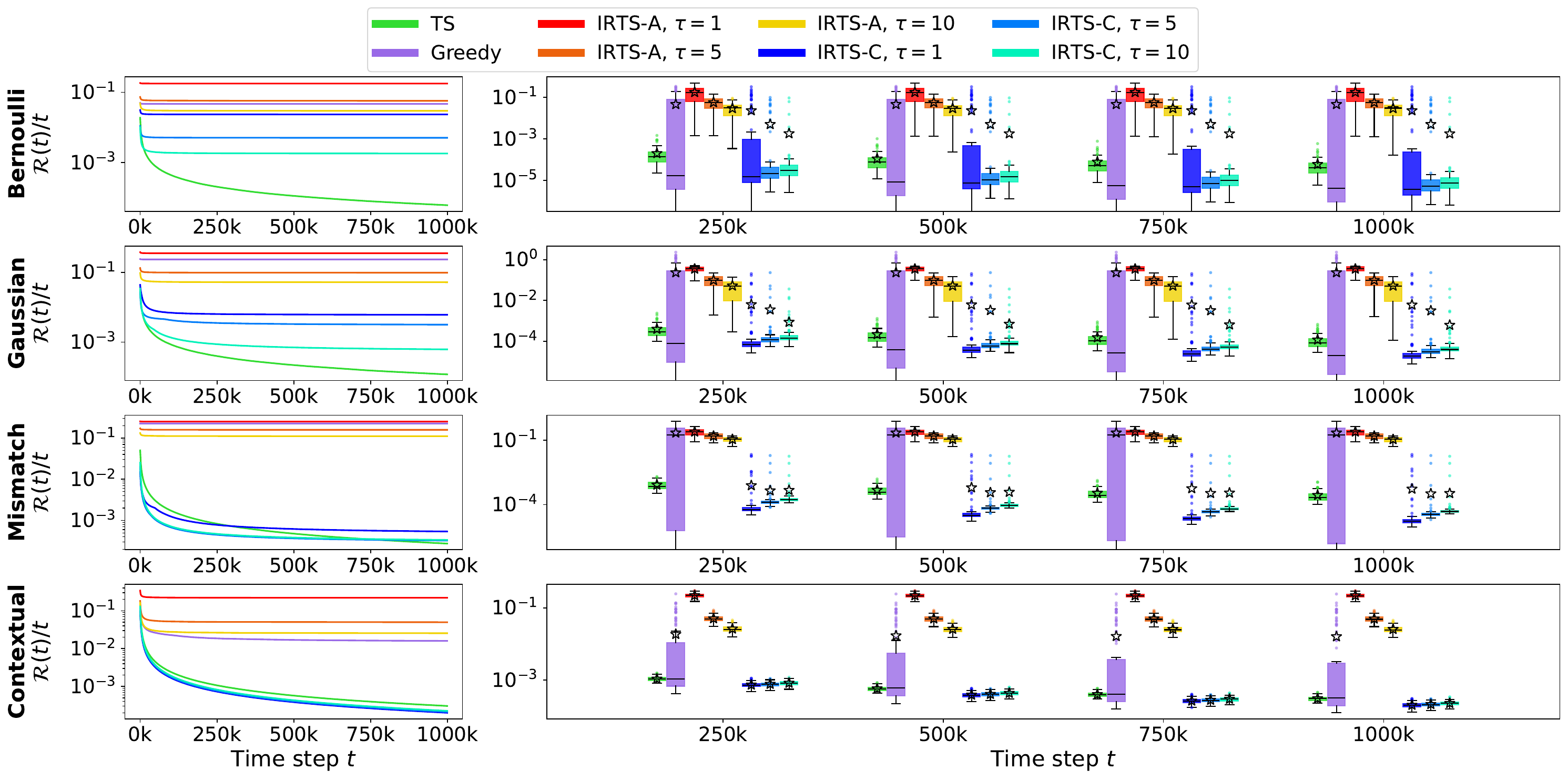}
    \caption{Average-regret-so-far \(\BR(t)/t\) (left column) and their corresponding box-plots (right column, with mean regrets displayed with a \(\star\) symbol) for Bayesian bandits with analytic models (100 runs).
    }
    \label{fig:experiments-analytic}
    \vspace{-1.5em}
\end{figure}

We show average-regret-so-far \(\BR(t)/t\) curves for each experiment in the left column of Figure \ref{fig:experiments-analytic} and summarise the final performance of each algorithm in Appendix \ref{app:experiments-analytic}, Table \ref{tab:bayesian}.
We observe the following behaviour:
\begin{itemize}[leftmargin=*]
    \item TS performs well across most tasks, achieving the best results in MAB tasks. For Bernoulli and Gaussian tasks, both IRTS-A and IRTS-C display linear regret, and their performance improves with increasing $\tau$, agreeing with our theoretical results. 
    \item The performance of IRTS-A is inferior to that of TS and IRTS-C for similar $\tau$, as expected from excessive exploration.
    \item In the contextual bandit task, IRTS-C outperforms TS, which we conjecture is due to the additional exploration that arises with observing a new context each round, thus mitigating the under-exploration of IRTS-C compared to the MAB tasks.
\end{itemize}

To further understand the regret profiles, we show in the right column of Figure \ref{fig:experiments-analytic} box plots that show the distributions over regrets every 250k timesteps, including $10\%/25\%/75\%/90\%$ percentiles and upper-tails.
Investigating the box-plots reveals a long-tail behaviour of IRTS-C results. While IRTS-C methods achieve linear average regrets, in most runs they obtain low-regret, often even lower than TS runs, and the few failure cases are catastrophic. This is consistent with under-exploration behaviour of IRTS-C relative to TS, so that a good trajectory of actions is not guaranteed.
\rev{We also present in Appendix~\ref{app:frequency} the frequency of greedy action selection across TS and IRTS on the contextual bandit task, directly showing decrease of IRTS-A and increase of IRTS-C in the relative frequency of greedy action selection relative to TS in this particular setting.}
However, empirically even using a small $\tau=1$ consistently outperforms a purely greedy strategy (equiv.~to $\tau=0$), significantly mitigating the severity of under-exploration in practice.

Motivated by the results in this section, going forward we report results in the main text for $\tau=1$ as exemplar, due to its strong performance-computation tradeoff in the contextual bandit task in the case of IRTS-C, and its relevance to prior literature in the case of IRTS-A, which is equivalent to the TS-LLM method investigated in \cite{sun2025tsllm} without the temperature scheduling.

\subsection{In-context bandit with TabPFN}\label{sec:experiments-tabpfn}

We present here results on a range of contextual bandit environments using a modern TabPFN \cite{tabpfn} in-context learning architecture.
\begin{itemize}
    \item \textbf{Wheel bandit:} a bandit task proposed in \cite{riquelme2018banditshowdown} specifically designed to test the exploration-exploitation capabilities of bandit algorithms. 
    \item \textbf{Movielens recommendation:} a bandit task adapted from \citet{nie2024evolve} to emulate movie recommendations from on user features based on semi-synthetic data. 
    \item \textbf{Open ML:} a bandit task derived from supervised learning datasets \cite{OpenML2025}. We add noise to the observed labels to incentivise more thorough exploration.
\end{itemize}
We defer to Appendix \ref{app:experiments-tabpfn} for a precise description of each task and experimental details.

\begin{figure}[t]
    \centering
    \includegraphics[width=1\linewidth]{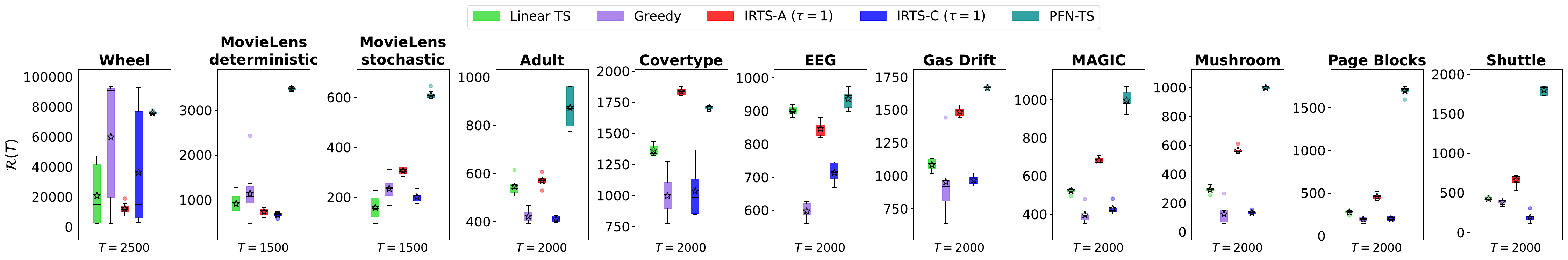}
    \caption{Box plot of cumulative regret $\mathcal{R}(T)$ across bandit tasks with horizons $T$. The box plots display the average across seeds with a $\star$ symbol. The Wheel and Movielens tasks are aggregated across 10 seeds and the OpenML tasks across 5.}
    \label{fig:wheel_movielens_openml}
    \vspace{-1.5em}
\end{figure}

We compare to greedy (with respect to TabPFN predictions), Linear TS \citep{agrawal2013linearthompson} \rev{and PFN-TS \citep{tan2026pfnts} baselines.
The PFN-TS paper does not provide publicly available code, so we evaluated our own implementation. While the original work uses TabICL \cite{qu2025tabicl} as PFN predictor, we  use the same TabPFN checkpoint used in other experiments for consistency. We tested joint and disjoint data encodings as described in \citet{tan2026pfnts} on Wheel, both MovieLens and Adult and EEG OpenML bandit tasks. We found that disjoint performed better in all these settings except Wheel. Therefore, all results we report for PFN-TS are with the disjoint encoding.}
Fig. \ref{fig:wheel_movielens_openml} shows the final cumulative regrets per task. On the wheel bandit, IRTS-A outperform LinTS, IRTS-C has competitive median performance but a heavy upper tail, and Greedy is the weakest. The wheel bandit design tests the exploration capabilities while requiring a flexible, non-linear model for reward approximation.
Greedy fails to adequately explore, and LinTS is not sufficiently expressive to capture the reward function, leading to high regret. TabPFN does not run into this limitation and IRTS-A ensures sufficient exploration. IRTS-C alleviates the frequency of the Greedy failure mode where most seeds get stuck with suboptimal regret, but does not resolve it entirely.
As explained in Appendix \ref{app:experiments-tabpfn} and \cite{nie2024evolve}, the Movielens data-generation process is well-aligned with the LinTS model, making it a strong baseline for this task.
We observe that IRTS-C is competitive with LinTS, outperforming it in the Deterministic variant.
While IRTS-C is competitive on Movielens variants tasks, IRTS-A does well on the Deterministic setting but badly, even worse than greedy, in the Stochastic environment.
The OpenML tasks come from classification datasets, so do not require as much exploration, and Greedy and IRTS-C approaches are more successful. \rev{While PFN-TS reports competitive performance in the original work, with our implementation it consistently underperforms across tasks.}

Overall, the optimality of a particular algorithm is dependent on the amount of exploration required by the task and, in the case of LinTS, whether the model is expressive enough.
IRTS-C is the only method that ranks first or second across all non-Wheel tasks.
Its weakness in the Wheel bandit is a mitigated version of the Greedy failure mode, where some seeds get stuck on suboptimal actions.
This is consistent with the results observed in the previous section, showing that it suffers from the same fundamental weakness of Greedy but greatly mitigates the frequency of such failure cases.
On the other hand, IRTS-A performs poorly in the OpenML tasks but is the strongest method on the Wheel bandit where exploration is crucial.
\vspace{-1em}

\subsection{In-context bandit with LLMs}
\label{sec:experiments-llms}

We evaluate the performance of various in-context methods for action-selection with LLMs. We choose the buttons bandit task \citep{krishnamurthy2024can}, where the agent selects between 5 buttons, each button yielding a Bernoulli reward. Four of them have Bernoulli parameter $p=0.6$ whereas the optimal one, shuffled every seed, has a probability of $p=0.8$. The experiments are run over 10 seeds and last 500 steps.
In our comparison, we include two philosophies for in-context LLM action-selection.
The first, common in the literature \citep{song2025reward, nie2024evolve, lim2025textbandit, dueling}, is to directly ask the LLM to choose which action it should pick next.
We refer to this as the Instruction baseline.
The second, which is more similar to how we implement IRTS with LLMs, involves using the LLM to predict what the next reward will be given a dataset in the prompt, and use these in-context predictions to carry out action-selection.
Under this framework, we evaluate greedy action selection, IRTS-A with $\tau=1$ (which coincides with TS-LLM from \citep{sun2025tsllm} without temperature scheduling) and our IRTS-C with $\tau=1$. As the experiments in this section strictly concern relative comparison of in-context action selection strategies with LLMs, we do not compare against traditional MAB baselines.
We use the open source Mistral-7B \citep{mistral}, Qwen3-14B \citep{qwen} and LLaMA-3.1-8B \citep{llama} models for our evaluations.

We observe that IRTS-C provides a competitive action-selection strategy. Our results highlight the importance of choosing an appropriate action-selection strategy.
This is both true in terms of the method in which the LLM's predictions are leveraged, in terms of instructing the model to pick an action vs asking it for a reward prediction, as well as in terms of effectively balancing exploration and exploitation.
The Instruction and IRTS-A methods exhibit slightly worse than random baseline, which would achieve an expected cumulative regret of 80 after 500 steps, suggesting that the LLM's noisy predictions already provide sufficient exploration.
To avoid introducing systematic bias in the evaluation, we break ties at random. This is a departure from the theoretical analysis and increases the exploratory profile of IRTS-A.
This further strengthens the empirical observation that, with complex models and noisy predictions, employing a greedier strategy, such as IRTS-C, is generally beneficial.

\vspace{-1em}

\begin{figure}
    \centering
    \includegraphics[width=\linewidth]{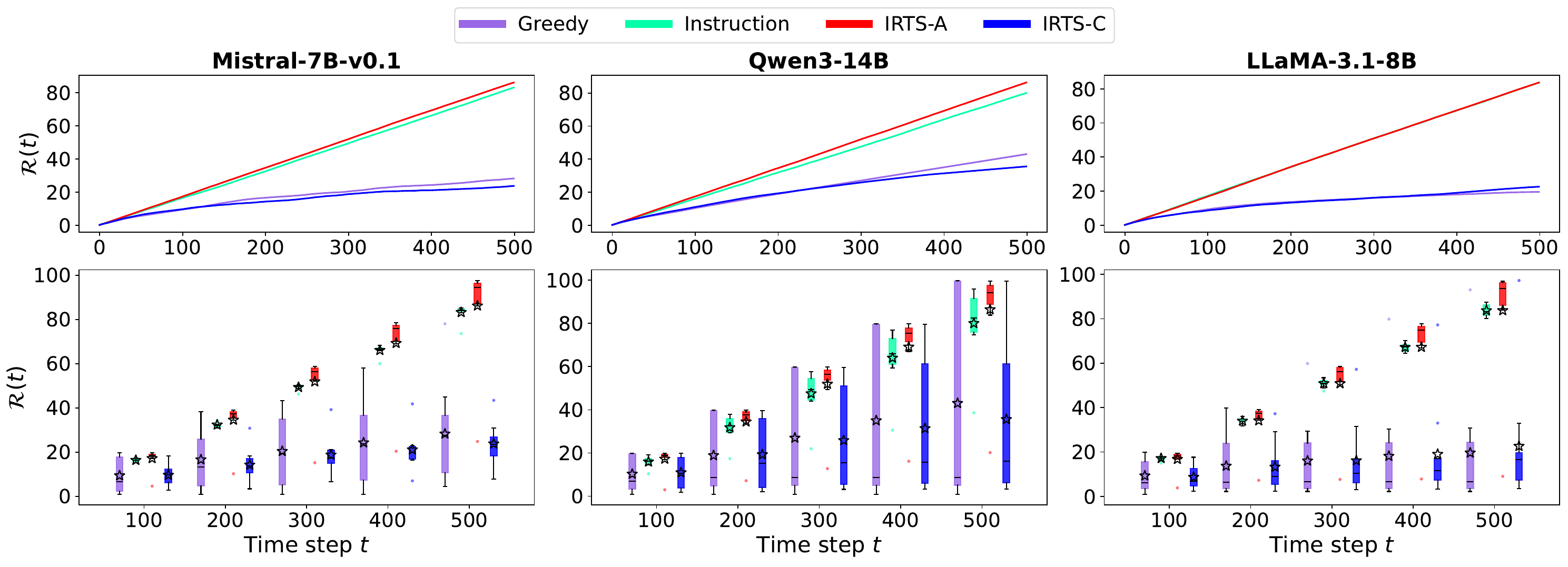}
    \caption{Average cumulative regret \(\BR(t)\) (top row) and corresponding box-plots (bottom row, with mean regrets displayed with a star \(\star\) symbol) for the buttons experiments with LLMs (10 runs).
    }
    \label{fig:llms}
    \vspace{-0.75em}
\end{figure}

\section{Discussion}
\paragraph{Limitations.}
Our work has limitations. We build on the interpretation of ICL as a form of Bayesian inference, which is debatable in practice \citep{chlon2025bayesianllms, falck2024context}. Despite this, we expect our work to become increasingly relevant as foundation models improve in quality and consistency of their in-context predictions, and IRTS still provides value regardless of whether this assumption is strictly true.
Secondly, the quality of predictions with LLMs is affected by long context windows \citep{longcontext}, although advances in ICL have led to improvements on this front \citep{baek2025revisiting, hao2022structured}.
Furthermore, IRTS-C queries the predictive mean, which requires accessing the model's logits. If this is not provided, the predictive mean would need to be estimated via additional sampling of the model.
Finally, the current implementation of our work is computationally sensitive to large action spaces, as it requires drawing \(\tau\) imagined rewards for each of the \(K\) available arms, with computation that scales as \(\mathcal{O}(K\tau)\).
This problem is mitigated by the fact that, in practice, even a small \(\tau=1\) can still lead to improved performance with IRTS-C.

\paragraph{Summary and future work.} 
We have introduced the IRTS framework, which enables approximate TS-like exploration for in-context learners, opening the door to leveraging the rich priors from foundation models for in-context decision-making in a principled and effective way. 
We proposed two practical instances (IRTS-A/C) and provided a theoretical analysis of their regret and variance profiles, where the theoretical results are verified on Bayesian bandits with analytic models. We conducted evaluations using TabPFN and LLM architectures, in which IRTS achieved competitive exploration-exploitation performance. Given \rev{IRTS-A's tendency to over-explore and IRTS-C's to under-explore}, a hybrid approach combining both, or a new mean reward estimator based on imagined outcomes, can potentially improve the exploration efficiency further. 

\section*{Acknowledgements}

FV was supported by an Imperial College Department of Computing PhD scholarship. ISJ and YL acknowledge the EPSRC StatML CDT (EP/S023151/1) and BASF funding through EPSRC prosperity partnership programme IConIC (EP/X025292/1). AAF acknowledges support from the United Kingdom Research and Innovation Turing AI Fellowship (EP/V025449/1).

\bibliography{main}
\bibliographystyle{iclr2027_conference}

\newpage
\appendix
\onecolumn

\section*{Appendix Contents}

The appendix is organised as follows.

\begin{itemize}
    \item \textbf{Section \ref{app:proofs-bayes}: Proofs of Theoretical Results.}
    Establishes the equivalence between sequentially generated imagined rewards and latent-conditioned samples, proves Lemmas \ref{lemma:em-var} and \ref{lemma:cm-var} on the empirical-mean-reward and conditional-mean-reward variances\rev{, provides examples of linear regret for both IRTS variants} and gives the information-theoretic proofs of Theorems \ref{thm:irtsa-regret}, \ref{thm:irtsc-regret} and \ref{thm:irts-contextual}.

    \item \textbf{Section \ref{app:contextual_algorithm}: Implicit Thompson Sampling for Contextual Bandits.}
    Extends IRTS-A and IRTS-C to the contextual setting, describing how imagined rewards are sampled conditional on the next context, and presents the corresponding pseudocode in Algorithm \ref{alg:predictive_sampling_contextual}.

    \item \textbf{Section \ref{app:further_results}: Additional Experimental Details.}
    Full specification of the experimental setup and supplementary results, organised by model class:
    \begin{itemize}
        \item \emph{Analytic experiments (Section \ref{app:experiments-analytic}):} bandit instances, outline of methods, and additional analytic results.
        \item \emph{TabPFN experiments (Section \ref{app:experiments-tabpfn}):} details on the experimental setup for the TabPFN setting. Description of each of the Wheel, Movielens and OpenML tasks. Numerical reporting of the results presented in the main paper and individual per-task regret curves.
        \item \emph{LLM experiments (Section \ref{app:experiments-llms}):} buttons-bandit setup, the three open-weight base models used (Qwen3-14B, Llama-3.1-8B, Mistral-7B-v0.1), the predictive action-selection methods (IRTS-A, IRTS-C), the greedy and instruction baselines, the vLLM inference setup, and additional LLM results.
    \end{itemize}

\end{itemize}
\clearpage
\section{Proofs for Bayesian Regret}
\label{app:proofs-bayes}

\subsection{Equivalence of autoregressive and latent-conditioned sampling}
\label{app:equivalence-proof}

We first prove Proposition~\ref{prop:equivalence}. Under the latent-variable sampling, conditional independence implies that
\[
p(z_{1:n})
=
\int p(\theta)\prod_{i=1}^n p(z_i\mid\theta)\,d\theta,
\]
which is the distribution obtained by first sampling $\theta\sim p(\theta)$ and then
sampling $z_{1:n}$ conditional on $\theta$ and then marginalising over $\theta$.

On the other hand, by the chain rule for probability,
\[
p(z_{1:n})
=
\prod_{i=1}^n p(z_i\mid z_{1:i-1}),
\]
which is exactly the joint distribution obtained by autoregressive sampling.
Hence the two sampling procedures induce the same joint distribution over $z_{1:n}$.
\hfill\(\square\)

\subsection{Proofs of the variance lemmas}

\begin{proof}[Proof of Lemma~\ref{lemma:em-var}]
By Proposition~\ref{prop:equivalence}, there is a representation in
which \(\theta_t\sim\pi_t\) is drawn once and, conditional on
\(\theta_t\), the variables
\(\widetilde Y_{t,a}^{(1)},\ldots,\widetilde Y_{t,a}^{(\tau)}\) are the elements corresponding to action $a$ from $\tau$
i.i.d. draws from \(p_{Y}(\cdot\mid\theta_t)\). Their rewards
\(R(\widetilde Y_{t,a}^{(i)})\) have mean \(\mu_a(\theta_t)\) and variance
\(\sigma_a^2(\theta_t)\). Hence
\[
    \E[\widehat\mu^A_{t,a}\mid\theta_t,\mathcal H_{t}]
    =
    \mu_a(\theta_t),
    \qquad
    \operatorname{Var}
    (\widehat\mu^A_{t,a}\mid\theta_t,\mathcal H_{t})
    =
    \frac{\sigma_a^2(\theta_t)}{\tau}.
\]
The tower property marginalising the left equation over $\theta_t$ then immediately proves the asserted expectation. On the other hand, the law of total
variance gives
\begin{align*}
    \operatorname{Var}
    (\widehat\mu^A_{t,a}\mid \mathcal H_{t})
    &=
    \E\left[
        \operatorname{Var}
        (\widehat\mu^A_{t,a}\mid\theta_t,\mathcal H_{t})
        \,\middle|\,\mathcal H_{t}
    \right]\\
    &\quad+
    \operatorname{Var}\left(
        \E[\widehat\mu^A_{t,a}\mid\theta_t,\mathcal H_{t}]
        \,\middle|\,\mathcal H_{t}
    \right)\\
    &=
    \frac1\tau
    \E[\sigma_a^2(\theta_t)\mid \mathcal H_{t}]
    +
    \operatorname{Var}(\mu_a(\theta_t)\mid \mathcal H_{t}).
\end{align*}
\end{proof}
\begin{proof}[Proof of Lemma~\ref{lemma:cm-var}]

Under the same representation, let \(Y^+_{t,a}\) be a fresh outcome from \(p_{Y_a}(\cdot\mid\theta_t)\). Fix an arm $a$. Then,
\[
\mathbb{E}\!\left[R(Y^+_{t,a}) \mid \theta_t,\mathcal H_t,\widetilde D_t\right]
=
\mathbb{E}\!\left[R(Y^+_{t,a}) \mid \theta_t\right]
=
\mu_a(\theta_t).
\]
Hence, by the tower property, marginalising
over $\theta_t|\mathcal H_t,\widetilde D_t$ gives
\[
\widehat\mu^C_{t,a}
=
\mathbb{E}\!\left[R(Y^+_{t,a}) \mid \mathcal H_t,\widetilde D_t\right]
=
\mathbb{E}\!\left[\mu_a(\theta_t) \mid \mathcal H_t,\widetilde D_t\right].
\]
Finally, marginalising over $\widetilde D_t|\mathcal H_t$, the tower property gives
\[
\mathbb{E}\!\left[\widehat\mu^C_{t,a}\mid\mathcal H_t\right]
=
\mathbb{E}\!\left[\mu_a(\theta_t)\mid\mathcal H_t\right].
\]

Applying the law of total variance,
\begin{align*}
    \operatorname{Var}(\mu_a(\theta_t)\mid \mathcal H_{t})
    &=
    \E\left[
        \operatorname{Var}
        (\mu_a(\theta_t)\mid \mathcal H_{t},\widetilde D_t)
        \,\middle|\,\mathcal H_{t}
    \right]\\
    &\quad+
    \operatorname{Var}\left(
        \E[\mu_a(\theta_t)\mid \mathcal H_{t},\widetilde D_t]
        \,\middle|\,\mathcal H_{t}
    \right)\\
    &\geq
    \operatorname{Var}
    (\widehat\mu^C_{t,a}\mid \mathcal H_{t}).
\end{align*}

Next, we address monotonicity in $\tau$.
Define
\(
\widetilde D_t^{(\tau)}
=
(\widetilde Y_t^{(1)},\ldots,\widetilde Y_t^{(\tau)}),
\)
where the synthetic observations are generated autoregressively, so that
$\widetilde D_t^{(\tau)}$ is a prefix of
$\widetilde D_t^{(\tau+1)}$. Recall that
\[
\widehat\mu^C_{t,a}(\tau)
=
\mathbb E\!\left[
\mu_a(\theta_t)
\mid
\mathcal H_t,\widetilde D_t^{(\tau)}
\right].
\]
Since conditioning on $\mathcal H_t,\widetilde D_t^{(\tau+1)}$
reveals all the information in
$\mathcal H_t,\widetilde D_t^{(\tau)}$, the tower property gives
\[
\mathbb E\!\left[
\widehat\mu^C_{t,a}(\tau+1)
\mid
\mathcal H_t,\widetilde D_t^{(\tau)}
\right]
=
\widehat\mu^C_{t,a}(\tau).
\]
Hence, by law of total variance conditional on $\mathcal{H}_t$,
\[
\begin{aligned}
\operatorname{Var}\!\left(
\widehat\mu^C_{t,a}(\tau+1)
\mid
\mathcal H_t
\right)
&=
\operatorname{Var}\!\left(
\widehat\mu^C_{t,a}(\tau)
\mid
\mathcal H_t
\right) \\
&\quad+
\mathbb E\!\left[
\operatorname{Var}\!\left(
\widehat\mu^C_{t,a}(\tau+1)
\mid
\mathcal H_t,\widetilde D_t^{(\tau)}
\right)
\middle|
\mathcal H_t
\right] \\
&\ge
\operatorname{Var}\!\left(
\widehat\mu^C_{t,a}(\tau)
\mid
\mathcal H_t
\right).
\end{aligned}
\]
Therefore,
\(
\operatorname{Var}\!\left(
\widehat\mu^C_{t,a}(\tau)
\mid
\mathcal H_t
\right)
\)
is nondecreasing in $\tau$.
\end{proof}

\rev{
\subsection{IRTS can incur linear regret}
}
\label{app:linearregret}
\rev{
We give examples for both IRTS-A and IRTS-C that show both can incur linear regret at fixed $\tau$.
}

\rev{
\paragraph{IRTS-A.} Irreducible reward noise can cause the suboptimal arm to be chosen with some probability at every step. Consider two independent Bernoulli arms with known means $0<p_2<p_1<1$, represented by a degenerate prior. Even with no epistemic uncertainty, the imagined empirical means remain random. The event that all $\tau$ imagined rewards for arm 2 are successes and all those for arm 1 are failures has probability $p_2^\tau(1-p_1)^\tau>0$, and forces selection of the suboptimal arm. Consequently,
\begin{equation}
\mathcal R(T)\ge
T(p_1-p_2)p_2^\tau(1-p_1)^\tau.
\end{equation}}

\rev{
\paragraph{IRTS-C.} Not having sufficient imaginary observations may lead the conditional mean to never change enough to select a different arm. Consider a known arm with deterministic reward $c\in(0,1)$, and a Bernoulli arm with mean $\theta\sim\mathrm{Beta}(1,b)$. For any fixed $\tau$, choose $b$ so that
\begin{equation}
\frac{1+\tau}{1+b+\tau}<c.
\end{equation}
Even after imagining $\tau$ successes, the uncertain arm’s conditional mean remains below $c$. IRTS-C therefore always selects the known arm and never learns about $\theta$. Since the prior assigns positive probability to $\theta>c$,
\begin{equation}
\mathcal R(T)
=T\mathbb E[\max(c,\theta)-c]
=T\frac{(1-c)^{b+1}}{b+1}.
\end{equation}
}

\subsection{A fixed-kernel posterior-matching bound}

We first establish a general bound for a family of algorithms that carry out action selection with a fixed-kernel randomised action rule, of which IRTS-A as a special case.
\rev{The following argument uses a fixed auxiliary target arm and an information-theoretic regret decomposition, similar to \citet{wen2021predictions}.}

Let
\(q(a\mid\theta)\) be any fixed randomised action rule:
\[
    q(a\mid\theta)\geq0,
    \qquad
    \sum_{a=1}^Kq(a\mid\theta)=1.
\]
Here ``fixed'' means that \(q\) does not depend on the round or realised
history. Define its one-step approximation error by
\begin{equation}
    \varepsilon(q)
    =
    \E\left[
        \sum_{a=1}^K q(a\mid\theta^\star)
        \left(
            \mu^\star(\theta^\star)-\mu_a(\theta^\star)
        \right)
    \right].
    \label{eq:fixed-approximation-error}
\end{equation}
Consider the posterior-sampling policy that draws
\(\theta_t\sim\pi_t\) and then
\(A_t\sim q(\cdot\mid\theta_t)\).
For reference, exact TS would correspond to $q$ placing its probability mass entirely on the action with greatest mean reward given $\theta_t$.

\begin{proposition}[Fixed-kernel posterior matching]
\label{prop:fixed-kernel}
Let \(B\) be an arm drawn once at the start of the episode, drawn conditionally on the true environment parameter which is itself drawn from the prior \(\theta^\star\sim \pi(\theta^\star)\) at the start of the episode. Suppose $B$ is then drawn according according to
\[
\Prb(B=a\mid\theta^\star)=q(a\mid\theta^\star),
\]
using auxiliary randomness independent of the algorithm and reward
process. Then
\begin{equation}
    \BR(T)
    \leq
    T\varepsilon(q)
    +
    \sqrt{\frac{KT\,H(B)}{2}}
    \leq
    T\varepsilon(q)
    +
    \sqrt{\frac{KT\log K}{2}}.
    \label{eq:fixed-kernel-bound}
\end{equation}
\end{proposition}

\begin{proof}
\medskip\noindent
\textbf{Step 1: posterior matching for the auxiliary arm.}
Because the auxiliary draw is not used to generate the history,
\(B\) and \(\mathcal H_{t}\) are conditionally independent given
\(\theta^\star\). For every \(a\in[K]\),
\begin{align}
    \Prb(B=a\mid \mathcal H_{t})
    &=
    \int q(a\mid\theta^\star)\,p(\theta^\star|\mathcal{H}_t)  \, d\theta^\star = \int q(a\mid\theta^\star)\,\pi_t(\theta^\star)  d\theta^\star,\label{eq:fixed-B-posterior}\\
    \Prb(A_t=a\mid \mathcal H_{t})
    &=
    \int q(a\mid\theta)\,\pi_t(\theta) d\theta.
    \label{eq:fixed-A-distribution}
\end{align}
Consequently,
\begin{equation}
    \Prb(A_t=a\mid \mathcal H_{t})
    =
    \Prb(B=a\mid \mathcal H_{t}).
    \label{eq:fixed-probability-matching}
\end{equation}
Moreover, because \(A_t\) is generated from a fresh posterior draw and
fresh rule randomisation,
\begin{equation}
    A_t
    \perp\!\!\!\perp
    (\theta^\star,B)
    \mid \mathcal H_{t}.
    \label{eq:fixed-conditional-independence}
\end{equation}
Thus \(A_t\) is an independent draw from the posterior distribution of
\(B\). This is the probability-matching property used in Proposition~2
of \citet[pp.~14--15]{russo2016information}, with \(B\) replacing their
optimal arm \(A^\star\).
This is the key property underlying the machinery from the proof in \citet{russo2016information}, and probability matching on the reference arm $B$ allows us to bound the regret relative to the policy that choses arms according to $q$.
The rest of the proof involves applying the same steps in \citet{russo2016information} to our setting, and accounting for the consequences of choosing arms that are suboptimal with respect to the $\theta_t$ samples.

\medskip\noindent
\textbf{Step 2: regret decomposition.}
For every \(t\),
\[
    \mu^\star(\theta^\star)-\mu_{A_t}(\theta^\star)
    =
    \left(
        \mu^\star(\theta^\star)-\mu_B(\theta^\star)
    \right)
    +
    \left(
        \mu_B(\theta^\star)-\mu_{A_t}(\theta^\star)
    \right).
\]
Since
\[
    \E[
        \mu^\star(\theta^\star)-\mu_B(\theta^\star)
    ]
    =
    \varepsilon(q),
\]
taking expectations and summing gives
\begin{equation}
    \BR(T)
    =
    T\varepsilon(q)
    +
    \E\left[
        \sum_{t=1}^T
        \left(
            \mu_B(\theta^\star)-\mu_{A_t}(\theta^\star)
        \right)
    \right].
    \label{eq:fixed-regret-decomposition}
\end{equation}
The arm \(B\) is drawn once and remains fixed over all rounds.

\medskip\noindent
\textbf{Step 3: one-round information bound.}
Fix a round \(t\) and, to avoid ambiguity in notation, a realised history \(\mathcal H_{t}=h\). From
\eqref{eq:fixed-probability-matching} and
\eqref{eq:fixed-conditional-independence},
\begin{align}
    &\E\left[
        \mu_B(\theta^\star)-\mu_{A_t}(\theta^\star)
        \mid \mathcal H_{t}=h
    \right]\notag\\
    &\quad=
    \sum_{a=1}^K
    \Prb(B=a\mid \mathcal H_{t}=h)
    \Big(
        \E[\mu_a(\theta^\star)\mid B=a,\mathcal H_{t}=h]
        -
        \E[\mu_a(\theta^\star)\mid \mathcal H_{t}=h]
    \Big).
    \label{eq:fixed-conditional-shortfall}
\end{align}
This is the analogue of the second identity in Proposition~2 of
\citet[p.~14]{russo2016information}.

Let \(Y_{t,a}\) be a fresh outcome of arm \(a\). We denote the law of a random variable with the symbol $\mathcal{L}$. Since
\(R(Y_{t,a})\in[0,1]\), Pinsker's inequality implies
\begin{align}
    &\left|
        \E[\mu_a(\theta^\star)\mid B=a,\mathcal H_{t}=h]
        -
        \E[\mu_a(\theta^\star)\mid \mathcal H_{t}=h]
    \right|\notag\\
    &\quad\leq
    \sqrt{
        \frac12
        \KL\left(
            \mathcal L(Y_{t,a}\mid B=a,\mathcal H_{t}=h)
            \,\middle\|\,
            \mathcal L(Y_{t,a}\mid \mathcal H_{t}=h)
        \right)
    }.
    \label{eq:fixed-pinsker}
\end{align}
This is Fact~9 of \citet[p.~15]{russo2016information}.

The KL representation of mutual information gives
\begin{align*}
    I(B;Y_{t,a}\mid \mathcal H_{t}=h)
    &=
    \sum_{b=1}^K
    \Prb(B=b\mid \mathcal H_{t}=h)\\
    &\quad\cdot
    \KL\left(
        \mathcal L(Y_{t,a}\mid B=b,\mathcal H_{t}=h)
        \,\middle\|\,
        \mathcal L(Y_{t,a}\mid \mathcal H_{t}=h)
    \right)\\
    &\geq
    \Prb(B=a\mid \mathcal H_{t}=h)\\
    &\quad\cdot
    \KL\left(
        \mathcal L(Y_{t,a}\mid B=a,\mathcal H_{t}=h)
        \,\middle\|\,
        \mathcal L(Y_{t,a}\mid \mathcal H_{t}=h)
    \right).
\end{align*}
Therefore, arms having positive conditional probability satisfy
\begin{align}
    &\left|
        \E[\mu_a(\theta^\star)\mid B=a,\mathcal H_{t}=h]
        -
        \E[\mu_a(\theta^\star)\mid \mathcal H_{t}=h]
    \right|\notag\\
    &\quad\leq
    \sqrt{
        \frac{
            I(B;Y_{t,a}\mid \mathcal H_{t}=h)
        }{
            2\Prb(B=a\mid \mathcal H_{t}=h)
        }
    }.
    \label{eq:fixed-mean-information}
\end{align}
Zero-probability arms contribute nothing to
\eqref{eq:fixed-conditional-shortfall}. Analogously to \citet{russo2016information}, substitution followed by the
triangle inequality and Cauchy--Schwarz gives
\begin{align}
    &\left|
    \E\left[
        \mu_B(\theta^\star)-\mu_{A_t}(\theta^\star)
        \mid \mathcal H_{t}=h
    \right]
    \right|\notag\\
    &\quad\leq
    \sqrt{
        \frac K2
        \sum_{a=1}^K
        \Prb(B=a\mid \mathcal H_{t}=h)
        I(B;Y_{t,a}\mid \mathcal H_{t}=h)
    }.
    \label{eq:fixed-cauchy}
\end{align}

Further, the mutual-information chain rule and the fact that $A_t$ is conditionally independent of $B$ given $\mathcal{H}_t$, in conjunction with
probability matching, give
\begin{align}
    I(B;(A_t,Y_{t,A_t})\mid \mathcal H_{t}=h)
    &=
    I(B;A_t\mid \mathcal H_{t}=h)
    +
    I(B;Y_{t,A_t}\mid A_t,\mathcal H_{t}=h)\notag\\
    &=
    \sum_{a=1}^K
    \Prb(B=a\mid \mathcal H_{t}=h)
    I(B;Y_{t,a}\mid \mathcal H_{t}=h).
    \label{eq:fixed-information-decomposition}
\end{align}
Combining \eqref{eq:fixed-cauchy} and
\eqref{eq:fixed-information-decomposition},
\begin{equation}
    \left|
    \E\left[
        \mu_B(\theta^\star)-\mu_{A_t}(\theta^\star)
        \mid \mathcal H_{t}=h
    \right]
    \right|
    \leq
    \sqrt{
        \frac K2
        I(B;(A_t,Y_{t,A_t})\mid \mathcal H_{t}=h)
    }.
    \label{eq:fixed-one-step}
\end{equation}
This is the counterpart of Proposition~3 of
\citet[p.~16]{russo2016information}; the calculation shows explicitly
that probability matching, regardless of the optimality of the target, is the
property used here.

\medskip\noindent
\textbf{Step 4: summing the information gains.}
Applying \eqref{eq:fixed-one-step} for each realised history, followed by
Jensen's inequality and Cauchy--Schwarz over time, yields
\begin{equation}
    \E\left[
        \sum_{t=1}^T
        \left(
            \mu_B(\theta^\star)-\mu_{A_t}(\theta^\star)
        \right)
    \right]
    \leq
    \sqrt{
        \frac{KT}{2}
        \sum_{t=1}^T
        I(B;(A_t,Y_{t,A_t})\mid \mathcal H_{t})
    }.
    \label{eq:fixed-sum-information}
\end{equation}
Because
\(\mathcal H_t=(\mathcal H_{t},A_t,Y_{t,A_t})\), the information
chain rule gives
\[
    \sum_{t=1}^T
    I(B;(A_t,Y_{t,A_t})\mid \mathcal H_{t})
    =
    I(B;\mathcal{H}_{T+1}).
\]
Finally,
\[
    I(B;\mathcal{H}_{T+1})
    =
    H(B)-H(B\mid \mathcal{H}_{T+1})
    \leq H(B)
    \leq\log K.
\]
Substitution into \eqref{eq:fixed-sum-information}, followed by
\eqref{eq:fixed-regret-decomposition}, proves
\eqref{eq:fixed-kernel-bound}.
\end{proof}

\subsection{Proof of Theorem~\ref{thm:irtsa-regret}}

For a fixed environment \(\theta\), let the IRTS-A rule generate $\tau$ i.i.d. outcome vecotrs
\(\widetilde Y^{(1)},\ldots,\widetilde Y^{(\tau)}
\sim p_{Y}(\cdot\mid\theta)\) where $\widetilde Y_k^{(\tau)}$ corresponds to the $k^\text{th}$ draw's element corresponding to action $a$
and define
\[
    \widehat\mu_a
    =
    \frac1\tau\sum_{i=1}^\tau R(\widetilde Y_a^{(i)}),
    \qquad
    \widehat A
    \in
    \arg\max_{a\in[K]}\widehat\mu_a.
\]
In combination with any arbitrary fixed tie-breaking rule, this induces the special randomised action decision rule
\[
    q_\tau(a\mid\theta)
    =
    \Prb(\widehat A=a\mid\theta).
\]
Therefore, the bound of IRTS-A can be analysed as a special case of the general fixed-kernel posterior matching bound.
It remains to bound the approximation error term $\varepsilon$.

\begin{lemma}[IRTS-A approximation error]
\label{lem:irtsa-approximation}
The approximation error of \(q_\tau\) satisfies
\[
    \varepsilon(q_\tau)
    \leq
    \sqrt{\frac{\log K}{2\tau}}.
\]
\end{lemma}

\begin{proof}
By definition,
\begin{equation}
    \varepsilon(q_\tau)
    =
    \E\left[
        \mu^\star(\theta^\star)
        -
        \mu_{\widehat A}(\theta^\star)
    \right].
    \label{eq:irtsa-approximation-equivalence}
\end{equation}
Fix \(\theta\), let
\[
    a^\star(\theta)
    \in
    \arg\max_{a\in[K]}\mu_a(\theta),
\]
and define \(\xi_a=\widehat\mu_a-\mu_a(\theta)\). Conditional on this
fixed \(\theta\), \(a^\star(\theta)\) is nonrandom. Since
\(\widehat A\) maximises the empirical mean rewards,
\begin{align}
    \mu^\star(\theta)-\mu_{\widehat A}(\theta)
    &=
    \widehat\mu_{a^\star(\theta)}
    -
    \xi_{a^\star(\theta)}
    -
    \widehat\mu_{\widehat A}
    +
    \xi_{\widehat A}\notag\\
    &\leq
    \xi_{\widehat A}-\xi_{a^\star(\theta)}\notag\\
    &\leq
    \max_{a\in[K]}\xi_a-\xi_{a^\star(\theta)}.
    \label{eq:irtsa-selection-inequality}
\end{align}
The empirical mean rewards are conditionally unbiased, and
\(a^\star(\theta)\) does not depend on the simulated outcomes. Hence
\[
    \E[\xi_{a^\star(\theta)}\mid\theta]=0
\]
and
\begin{equation}
    \E[
        \mu^\star(\theta)-\mu_{\widehat A}(\theta)
        \mid\theta
    ]
    \leq
    \E\left[
        \max_{a\in[K]}\xi_a
        \,\middle|\,\theta
    \right].
    \label{eq:irtsa-max-reduction}
\end{equation}

Hoeffding's lemma applied to
\(R(\widetilde Y_a^{(i)})\in[0,1]\)
\citep{hoeffding1963probability} implies that, for every \(\lambda>0\),
\begin{equation}
    \E[e^{\lambda\xi_a}\mid\theta]
    \leq
    \exp\left(\frac{\lambda^2}{8\tau}\right).
    \label{eq:irtsa-hoeffding}
\end{equation}
The log-sum-exp inequality and Jensen's inequality give
\begin{align*}
    \E\left[
        \max_{a\in[K]}\xi_a
        \,\middle|\,\theta
    \right]
    &\leq
    \frac1\lambda
    \log
    \left(
        \sum_{a=1}^K
        \E[e^{\lambda\xi_a}\mid\theta]
    \right)\\
    &\leq
    \frac{\log K}{\lambda}
    +
    \frac{\lambda}{8\tau}.
\end{align*}
This argument uses only linearity of expectation and does not require
the \(\xi_a\) to be independent. Choosing
\(\lambda=\sqrt{8\tau\log K}\) yields
\[
    \E\left[
        \max_{a\in[K]}\xi_a
        \,\middle|\,\theta
    \right]
    \leq
    \sqrt{\frac{\log K}{2\tau}}.
\]
The bound holds for every \(\theta\). Combining it with
\eqref{eq:irtsa-approximation-equivalence} and
\eqref{eq:irtsa-max-reduction}, then integrating over the prior, proves
the result.
\end{proof}

\begin{proof}[Proof of Theorem~\ref{thm:irtsa-regret}]
Apply Proposition~\ref{prop:fixed-kernel} with \(q=q_\tau\), which with Lemma~\ref{lem:irtsa-approximation}
then gives
\[
    \BR(T)
    \leq
    T\sqrt{\frac{\log K}{2\tau}}
    +
    \sqrt{\frac{KT\log K}{2}}.
\]
\end{proof}

\subsection{Proof of Theorem~\ref{thm:irtsc-regret}}

Unlike IRTS-A, the choice of arm is now no longer conditionally independent of history given $\theta_t$, as the conditional mean used by IRTS-C has an explicit dependence on the history even after observing synthetic data.
This means there is no fixed arm $B$ that will enable us to carry out probability matching as is done in the proof IRTS-A. As such, we must adapt the proof to draw a different reference arm $B_t$ each round.

\begin{proof}
\medskip\noindent
\textbf{Step 1: posterior matching for a round-dependent auxiliary arm.}
For each \(t\), conditionally on
\((\theta^\star,\mathcal H_{t})\). Consider generating $\tau$ outcome vector samples from the ground-truth environment $\theta^\star$
\[
    \widetilde Y_{t}^{B,(1)},\ldots,
    \widetilde Y_{t}^{B,(\tau)}
    \sim p_{Y}(\cdot\mid\theta^\star),
\]
and let $\widetilde{D}_t^B$ denote this set of synthetic observations.
All \(\tau\) auxiliary outcome vectors are generated from the same
\(\theta^\star\), using fresh randomness independent of the algorithm
and outcome process. Define
\[
    \widehat\mu_{t,a}^{C,B}
    =
    \E\left[
        R(Y_{t,a})
        \,\middle|\,
        \mathcal H_{t},\widetilde D_t^B
    \right],
    \qquad
    B_t
    \in
    \arg\max_{a\in[K]}\widehat\mu_{t,a}^{C,B}.
\]
where $B_t$ is chosen with some fixed arbitrary tie breaking rule if necessary. Equivalently, we have
\[
    B_t
    \sim
    q_{t,\tau}(\cdot\mid\theta^\star,\mathcal H_{t}),
\]
for some induced randomised rule $q_{t,\tau}$, where the randomness is induced from the $\tau$ imagined reward samples.
For every realised history \(h\),
\begin{align}
    \Prb(B_t=a\mid \mathcal H_{t}=h)
    &=
    \int q_{t,\tau}(a\mid\theta,h)\,\pi_t(\theta) \, d\theta,
    \label{eq:irtsc-B-posterior}\\
    \Prb(A_t=a\mid \mathcal H_{t}=h)
    &=
    \int q_{t,\tau}(a\mid\theta,h)\,\pi_t(\theta) \, d\theta.
    \label{eq:irtsc-A-posterior}
\end{align}
Consequently,
\[
    \Prb(A_t=a\mid \mathcal H_{t})
    =
    \Prb(B_t=a\mid \mathcal H_{t}).
    \label{eq:irtsc-matching}
\]
Fresh and mutually independent algorithmic and auxiliary randomness also
gives
\begin{equation}
    A_t
    \perp\!\!\!\perp
    (\theta^\star,B_t)
    \mid \mathcal H_{t}.
    \label{eq:irtsc-independence}
\end{equation}
This posterior-matching property holds separately at every round. Unlike
IRTS-A, a single auxiliary arm cannot be shared over time because
\(q_{t,\tau}\) changes with the current posterior.

\medskip\noindent
\textbf{Step 2: regret decomposition.}
For each \(t\),
\[
    \mu^\star(\theta^\star)-\mu_{A_t}(\theta^\star)
    =
    \left(
        \mu^\star(\theta^\star)-\mu_{B_t}(\theta^\star)
    \right)
    +
    \left(
        \mu_{B_t}(\theta^\star)-\mu_{A_t}(\theta^\star)
    \right).
\]
In step~5, we will prove the uniform approximation bound
\begin{equation}
    \E\left[
        \mu^\star(\theta^\star)-\mu_{B_t}(\theta^\star)
        \,\middle|\,
        \mathcal H_{t}
    \right]
    \leq
    \sqrt{\frac{\log K}{2\tau}}.
    \label{eq:irtsc-approximation}
\end{equation}
It follows that
\begin{align}
    \BR(T)
    &\leq
    T\sqrt{\frac{\log K}{2\tau}}
    +
    \E\left[
        \sum_{t=1}^T
        \left(
            \mu_{B_t}(\theta^\star)
            -
            \mu_{A_t}(\theta^\star)
        \right)
    \right].
    \label{eq:irtsc-regret-decomposition}
\end{align}

\medskip\noindent
\textbf{Step 3: one-round information bound.}
Fix \(t\) and \(\mathcal H_{t}=h\). By
\eqref{eq:irtsc-matching} and \eqref{eq:irtsc-independence},
\begin{align}
    &\E\left[
        \mu_{B_t}(\theta^\star)-\mu_{A_t}(\theta^\star)
        \mid \mathcal H_{t}=h
    \right]\notag\\
    &\quad=
    \sum_{a=1}^K
    \Prb(B_t=a\mid \mathcal H_{t}=h)
    \Big(
        \E[\mu_a(\theta^\star)\mid B_t=a,\mathcal H_{t}=h]
        -
        \E[\mu_a(\theta^\star)\mid \mathcal H_{t}=h]
    \Big).
    \label{eq:irtsc-conditional-shortfall}
\end{align}
Let \(Y_{t,a}\) again denote the potential outcome of arm \(a\). 
As in the proof for Theorem \ref{thm:irtsa-regret}, Pinsker's
inequality, the KL representation of mutual information, and
Cauchy--Schwarz give
\begin{align}
    &\left|
    \E\left[
        \mu_{B_t}(\theta^\star)-\mu_{A_t}(\theta^\star)
        \mid \mathcal H_{t}=h
    \right]
    \right|\notag\\
    &\quad\leq
    \sqrt{
        \frac K2
        \sum_{a=1}^K
        \Prb(B_t=a\mid \mathcal H_{t}=h)
        I(B_t;Y_{t,a}\mid \mathcal H_{t}=h)
    }.
    \label{eq:irtsc-cauchy}
\end{align}
The same chain-rule calculation as in
\eqref{eq:fixed-information-decomposition}, now with \(B_t\), yields
\begin{align}
    I(B_t;(A_t,Y_{t,A_t})\mid \mathcal H_{t}=h)
    =
    \sum_{a=1}^K
    \Prb(B_t=a\mid \mathcal H_{t}=h)
    I(B_t;Y_{t,a}\mid \mathcal H_{t}=h).
    \label{eq:irtsc-information-decomposition}
\end{align}
Combining \eqref{eq:irtsc-cauchy} and
\eqref{eq:irtsc-information-decomposition},
\begin{equation}
    \left|
    \E\left[
        \mu_{B_t}(\theta^\star)-\mu_{A_t}(\theta^\star)
        \mid \mathcal H_{t}=h
    \right]
    \right|
    \leq
    \sqrt{
        \frac K2
        I(B_t;(A_t,Y_{t,A_t})\mid \mathcal H_{t}=h)
    }.
    \label{eq:irtsc-one-step}
\end{equation}

\medskip\noindent
\textbf{Step 4: summing and telescoping the information gains.}
The tower property, Jensen's inequality, and Cauchy--Schwarz give
\begin{align}
    &\E\left[
        \sum_{t=1}^T
        \left(
            \mu_{B_t}(\theta^\star)
            -
            \mu_{A_t}(\theta^\star)
        \right)
    \right]\notag\\
    &\quad\leq
    \sqrt{
        \frac{KT}{2}
        \sum_{t=1}^T
        I(B_t;(A_t,Y_{t,A_t})\mid \mathcal H_{t})
    }.
    \label{eq:irtsc-sum-information}
\end{align}

The target \(B_t\) is freshly generated at each round, so unlike with IRTS-A its information
gains do not themselves telescope. Conditional on
\((\theta^\star,\mathcal H_{t})\), however, the auxiliary randomisation
generating \(B_t\) is independent of
\((A_t,Y_{t,A_t})\). Thus $B_t$ is conditionally independent of $(A_t, Y_{A_t, t})$ given $(\theta^\star, \mathcal{H_t})$.
The conditional data-processing inequality therefore gives
\[
    I(B_t;(A_t,Y_{t,A_t})\mid \mathcal H_{t})
    \leq
    I(\theta^\star;(A_t,Y_{t,A_t})\mid \mathcal H_{t}).
\]
Because
\(\mathcal H_t=(\mathcal H_{t},A_t,Y_{t,A_t})\), the chain rule
yields
\begin{align}
    \sum_{t=1}^T
    I(B_t;(A_t,Y_{t,A_t})\mid \mathcal H_{t})
    &\leq
    \sum_{t=1}^T
    I(\theta^\star;(A_t,Y_{t,A_t})\mid \mathcal H_{t})\notag\\
    &=
    I(\theta^\star;\mathcal{H}_{T+1}).
    \label{eq:irtsc-parameter-chain-rule}
\end{align}
Substitution into \eqref{eq:irtsc-sum-information} gives
\begin{equation}
    \E\left[
        \sum_{t=1}^T
        \left(
            \mu_{B_t}(\theta^\star)
            -
            \mu_{A_t}(\theta^\star)
        \right)
    \right]
    \leq
    \sqrt{
        \frac{KT}{2}
        I(\theta^\star;\mathcal{H}_{T+1})
    }.
    \label{eq:irtsc-tracking-bound}
\end{equation}

If \(\theta^\star\) is discrete with finite entropy, then \(A^\star\) is
a function of \(\theta^\star\), so
\begin{align}
    I(\theta^\star;\mathcal{H}_{T+1})
    &=
    I(A^\star;\mathcal{H}_{T+1})
    +
    I(\theta^\star;\mathcal{H}_{T+1}\mid A^\star)\notag\\
    &\leq
    H(A^\star)+H(\theta^\star\mid A^\star)\notag\\
    &=
    H(\theta^\star).
    \label{eq:irtsc-discrete-entropy}
\end{align}

\medskip\noindent
\textbf{Step 5: IRTS-C approximation error.}
Fix \(\mathcal H_{t}=h\). For the auxiliary dataset
\(\widetilde D_t^B\), define the empirical mean rewards and their
maximiser by
\[
    \overline R_{t,a}^B
    =
    \frac1\tau\sum_{i=1}^\tau
    R(\widetilde Y_{t,a}^{B,(i)}),
    \qquad
    \widehat A_t
    \in
    \arg\max_{a\in[K]}\overline R_{t,a}^B.
\]
By construction,
\[
    B_t
    \in
    \arg\max_{a\in[K]}
    \E\left[
        R(Y_{t,a})
        \,\middle|\,
        \mathcal H_{t}=h,\widetilde D_t^B
    \right].
\]
In addition, since \(\widehat A_t\) is deterministic given 
\(\widetilde D_t^B\), the conditional optimality of \(B_t\) gives
\begin{align*}
    \E\left[
        R(Y_{t,B_t})
        \,\middle|\,
        \mathcal H_{t}=h,\widetilde D_t^B
    \right]
    \geq
    \E\left[
        R(Y_{t,\widehat A_t})
        \,\middle|\,
        \mathcal H_{t}=h,\widetilde D_t^B
    \right].
\end{align*}
Subtracting both sides from the same conditional expectation of
\(\mu^\star(\theta^\star)\) and averaging over
\(\widetilde D_t^B\) yields
\begin{align}
    &\E\left[
        \mu^\star(\theta^\star)-\mu_{B_t}(\theta^\star)
        \,\middle|\,
        \mathcal H_{t}=h
    \right]\notag\\
    &\quad\leq
    \E\left[
        \mu^\star(\theta^\star)
        -
        \mu_{\widehat A_t}(\theta^\star)
        \,\middle|\,
        \mathcal H_{t}=h
    \right].
    \label{eq:irtsc-bayes-dominance}
\end{align}

It remains to bound the right-hand side. Fix \(\theta\), condition
further on \(\theta^\star=\theta\), and define
\[
    a^\star(\theta)
    \in
    \arg\max_{a\in[K]}\mu_a(\theta),
    \qquad
    \xi_a
    =
    \overline R_{t,a}^B-\mu_a(\theta).
\]
The same selection inequality used in
\eqref{eq:irtsa-selection-inequality} gives
\[
    \mu^\star(\theta)-\mu_{\widehat A_t}(\theta)
    \leq
    \max_{a\in[K]}\xi_a-\xi_{a^\star(\theta)}.
\]
Conditional on \((\mathcal H_{t}=h,\theta^\star=\theta)\), the
empirical mean rewards are unbiased and \(a^\star(\theta)\) is
nonrandom. Hoeffding's lemma and
the same log-sum-exp calculation used for IRTS-A therefore give
\begin{align*}
    &\E\left[
        \mu^\star(\theta)-\mu_{\widehat A_t}(\theta)
        \,\middle|\,
        \mathcal H_{t}=h,\theta^\star=\theta
    \right]\\
    &\quad\leq
    \sqrt{\frac{\log K}{2\tau}}.
\end{align*}
The calculation does not require independence across arms. Taking expectations over  \(\theta\) and applying
\eqref{eq:irtsc-bayes-dominance} proves
\eqref{eq:irtsc-approximation}.

Finally, \eqref{eq:irtsc-regret-decomposition} and
\eqref{eq:irtsc-tracking-bound} prove
\eqref{eq:irtsc-regret}.
\end{proof}

\subsection{Proof of Theorem~\ref{thm:irts-contextual}}

The proof for the contextual regret bound of IRTS-A and IRTS-C under i.i.d. contexts is almost identical to that of IRTS-C, as the conditioning on i.i.d. contexts does not affect the key probability matching properties or the conditioning structure that the proof relies on.
In the contextual setting, the history includes contexts, so $\mathcal{H}_t = (X_1, A_1, Y_{1, A_1},\cdots, X_{t-1}, A_{t-1}, Y_{t-1, A_{t-1}})$.

\begin{proof}
Let $M\in\{A,C\}$ denote either contextual IRTS variant. We assume that
$X_1,\ldots,X_T\stackrel{\mathrm{i.i.d.}}{\sim}\rho$, independently of
$\theta^\star$, and write
\[
    \mu_a(x;\theta)
    =
    \E\!\left[
        R(Y_{t,a})
        \,\middle|\,
        X_t=x,\theta^\star=\theta
    \right],
    \qquad
    \mu^\star(x;\theta)
    =
    \max_{a\in[K]}\mu_a(x;\theta).
\]

\medskip\noindent
\textbf{Step 1: posterior matching conditional on the context.}
Fix a round $t$. Conditional on
$(\theta^\star,\mathcal H_t,X_t)$, generate an auxiliary synthetic
block using the same construction as contextual IRTS-$M$, but with fresh
randomness independent of the algorithm and outcome process. Let $B_t$
denote the arm selected from this auxiliary block.

Equivalently, for some randomised decision rule
$q^M_{t,\tau}$,
\[
    B_t
    \sim
    q^M_{t,\tau}
    (\cdot\mid\theta^\star,\mathcal H_t,X_t).
\]
Since $X_t$ is independent of $(\theta^\star,\mathcal H_t)$,
\(
    p(\theta^\star\mid\mathcal H_t,X_t)
    =
    p(\theta^\star\mid\mathcal H_t)
    =
    \pi_t(\theta^\star).
\)
Hence, for every realised $(\mathcal H_t,X_t)=(h,x)$,
\begin{align}
    \Prb(B_t=a\mid \mathcal H_t=h,X_t=x)
    &=
    \int
    q^M_{t,\tau}(a\mid\theta,h,x)\,
    \pi_t(\theta) \, d\theta,
    \label{eq:context-B-posterior}\\
    \Prb(A_t=a\mid \mathcal H_t=h,X_t=x)
    &=
    \int
    q^M_{t,\tau}(a\mid\theta,h,x)\,
    \pi_t(\theta) \, d\theta.
    \label{eq:context-A-posterior}
\end{align}
Consequently,
\begin{equation}
    \Prb(A_t=a\mid\mathcal H_t,X_t)
    =
    \Prb(B_t=a\mid\mathcal H_t,X_t).
    \label{eq:context-matching}
\end{equation}
Moreover, since $A_t$ is generated with fresh randomness independent of $\theta^\star$ and $B_t$, we have
\begin{equation}
    A_t
    \perp\!\!\!\perp
    \bigl(\theta^\star,B_t,Y_{t,1},\ldots,Y_{t,K}\bigr)
    \mid
    (\mathcal H_t,X_t).
    \label{eq:context-independence}
\end{equation}

\medskip\noindent
\textbf{Step 2: regret decomposition.}
For each $t$,
\begin{align*}
    \mu^\star(X_t;\theta^\star)
    -
    \mu_{A_t}(X_t;\theta^\star)
    &=
    \Bigl(
        \mu^\star(X_t;\theta^\star)
        -
        \mu_{B_t}(X_t;\theta^\star)
    \Bigr) \\
    &\quad+
    \Bigl(
        \mu_{B_t}(X_t;\theta^\star)
        -
        \mu_{A_t}(X_t;\theta^\star)
    \Bigr).
\end{align*}
Step~5 proves, for both $M=A$ and $M=C$, that
\begin{equation}
    \E\!\left[
        \mu^\star(X_t;\theta^\star)
        -
        \mu_{B_t}(X_t;\theta^\star)
        \,\middle|\,
        \mathcal H_t,X_t
    \right]
    \leq
    \sqrt{\frac{\log K}{2\tau}}.
    \label{eq:context-approximation}
\end{equation}
Therefore,
\begin{align}
    \BR(T)
    &\leq
    T\sqrt{\frac{\log K}{2\tau}}
    +
    \E\!\left[
        \sum_{t=1}^T
        \left(
            \mu_{B_t}(X_t;\theta^\star)
            -
            \mu_{A_t}(X_t;\theta^\star)
        \right)
    \right].
    \label{eq:context-regret-decomposition}
\end{align}

\medskip\noindent
\textbf{Step 3: one-round information bound.}
Fix $t$ and $(\mathcal H_t,X_t)=(h,x)$. By
\eqref{eq:context-matching} and \eqref{eq:context-independence},
\begin{align}
    &\E\!\left[
        \mu_{B_t}(x;\theta^\star)
        -
        \mu_{A_t}(x;\theta^\star)
        \,\middle|\,
        \mathcal H_t=h,X_t=x
    \right]
    \notag\\
    &\quad=
    \sum_{a=1}^K
    \Prb(B_t=a\mid\mathcal H_t=h,X_t=x)
    \Bigl(
        \E[
            \mu_a(x;\theta^\star)
            \mid
            B_t=a,\mathcal H_t=h,X_t=x
        ]
        \notag\\
    &\hspace{45mm}
        -
        \E[
            \mu_a(x;\theta^\star)
            \mid
            \mathcal H_t=h,X_t=x
        ]
    \Bigr).
    \label{eq:context-shortfall}
\end{align}

For any arm having positive conditional probability, Pinsker's
inequality and the KL representation of mutual information give
\begin{align}
    &\left|
        \E[
            \mu_a(x;\theta^\star)
            \mid
            B_t=a,\mathcal H_t=h,X_t=x
        ]
        -
        \E[
            \mu_a(x;\theta^\star)
            \mid
            \mathcal H_t=h,X_t=x
        ]
    \right|
    \notag\\
    &\qquad\leq
    \sqrt{
        \frac{
            I(B_t;Y_{t,a}
            \mid\mathcal H_t=h,X_t=x)
        }{
            2\Prb(B_t=a
            \mid\mathcal H_t=h,X_t=x)
        }
    }.
    \label{eq:context-pinsker}
\end{align}
Substituting \eqref{eq:context-pinsker} into
\eqref{eq:context-shortfall}, followed by the triangle inequality and
Cauchy--Schwarz, yields
\begin{align}
    &\left|
    \E\!\left[
        \mu_{B_t}(x;\theta^\star)
        -
        \mu_{A_t}(x;\theta^\star)
        \,\middle|\,
        \mathcal H_t=h,X_t=x
    \right]
    \right|
    \notag\\
    &\qquad\leq
    \sqrt{
        \frac K2
        \sum_{a=1}^K
        \Prb(B_t=a\mid\mathcal H_t=h,X_t=x)
        I(B_t;Y_{t,a}\mid\mathcal H_t=h,X_t=x)
    }.
    \label{eq:context-cauchy}
\end{align}

The mutual-information chain rule, conditional independence
\eqref{eq:context-independence}, and probability matching give
\begin{align}
    &I\!\left(
        B_t;(A_t,Y_{t,A_t})
        \mid\mathcal H_t=h,X_t=x
    \right)
    \notag\\
    &\quad=
    I(B_t;A_t\mid\mathcal H_t=h,X_t=x)
    +
    I(B_t;Y_{t,A_t}
      \mid A_t,\mathcal H_t=h,X_t=x)
    \notag\\
    &\quad=
    \sum_{a=1}^K
    \Prb(B_t=a\mid\mathcal H_t=h,X_t=x)
    I(B_t;Y_{t,a}\mid\mathcal H_t=h,X_t=x).
    \label{eq:context-information-decomposition}
\end{align}
Combining \eqref{eq:context-cauchy} and
\eqref{eq:context-information-decomposition},
\begin{equation}
    \left|
    \E\!\left[
        \mu_{B_t}(X_t;\theta^\star)
        -
        \mu_{A_t}(X_t;\theta^\star)
        \,\middle|\,
        \mathcal H_t,X_t
    \right]
    \right|
    \leq
    \sqrt{
        \frac K2
        I\!\left(
            B_t;(A_t,Y_{t,A_t})
            \mid\mathcal H_t,X_t
        \right)
    }.
    \label{eq:context-one-step}
\end{equation}

\medskip\noindent
\textbf{Step 4: summing and telescoping the information gains.}
Taking expectations in \eqref{eq:context-one-step}, followed by
Jensen's inequality and Cauchy--Schwarz over time, gives
\begin{align}
    &\E\!\left[
        \sum_{t=1}^T
        \left(
            \mu_{B_t}(X_t;\theta^\star)
            -
            \mu_{A_t}(X_t;\theta^\star)
        \right)
    \right]
    \notag\\
    &\qquad\leq
    \sqrt{
        \frac{KT}{2}
        \sum_{t=1}^T
        I\!\left(
            B_t;(A_t,Y_{t,A_t})
            \mid\mathcal H_t,X_t
        \right)
    }.
    \label{eq:context-sum-information}
\end{align}

The target $B_t$ is freshly generated at each round, so its information
gains do not themselves telescope. Conditional on
$(\theta^\star,\mathcal H_t,X_t)$, however, the auxiliary randomisation
generating $B_t$ is independent of $(A_t,Y_{t,A_t})$. Hence
\[
    B_t
    \perp\!\!\!\perp
    (A_t,Y_{t,A_t})
    \mid
    (\theta^\star,\mathcal H_t,X_t),
\]
and the conditional data-processing inequality gives
\begin{equation}
    I\!\left(
        B_t;(A_t,Y_{t,A_t})
        \mid\mathcal H_t,X_t
    \right)
    \leq
    I\!\left(
        \theta^\star;(A_t,Y_{t,A_t})
        \mid\mathcal H_t,X_t
    \right).
    \label{eq:context-data-processing}
\end{equation}

Since the contexts are i.i.d. and independent of $\theta^\star$,
\[
    I(\theta^\star;X_t\mid\mathcal H_t)=0.
\]
Therefore, using
$\mathcal H_{t+1}
=(\mathcal H_t,X_t,A_t,Y_{t,A_t})$,
the chain rule gives
\begin{align}
    I(\theta^\star;\mathcal H_{T+1})
    &=
    \sum_{t=1}^T
    I\!\left(
        \theta^\star;
        (X_t,A_t,Y_{t,A_t})
        \mid\mathcal H_t
    \right)
    \notag\\
    &=
    \sum_{t=1}^T
    I(\theta^\star;X_t\mid\mathcal H_t)
    +
    \sum_{t=1}^T
    I\!\left(
        \theta^\star;
        (A_t,Y_{t,A_t})
        \mid\mathcal H_t,X_t
    \right)
    \notag\\
    &=
    \sum_{t=1}^T
    I\!\left(
        \theta^\star;
        (A_t,Y_{t,A_t})
        \mid\mathcal H_t,X_t
    \right).
    \label{eq:context-parameter-chain-rule}
\end{align}
Combining \eqref{eq:context-data-processing} and
\eqref{eq:context-parameter-chain-rule},
\begin{equation}
    \sum_{t=1}^T
    I\!\left(
        B_t;(A_t,Y_{t,A_t})
        \mid\mathcal H_t,X_t
    \right)
    \leq
    I(\theta^\star;\mathcal H_{T+1}).
    \label{eq:context-information-telescope}
\end{equation}
Substitution into \eqref{eq:context-sum-information} gives
\begin{equation}
    \E\!\left[
        \sum_{t=1}^T
        \left(
            \mu_{B_t}(X_t;\theta^\star)
            -
            \mu_{A_t}(X_t;\theta^\star)
        \right)
    \right]
    \leq
    \sqrt{
        \frac{KT}{2}
        I(\theta^\star;\mathcal H_{T+1})
    }.
    \label{eq:context-tracking-bound}
\end{equation}

\medskip\noindent
\textbf{Step 5: approximation error.}
Fix $(\mathcal H_t,X_t)=(h,x)$. Conditional on
$(\theta^\star,\mathcal H_t,X_t)$, generate $\tau$ synthetic outcome vectors
\[
    \widetilde{ Y}_t^{B,(1)},\ldots,
    \widetilde{ Y}_t^{B,(\tau)}
    \stackrel{\mathrm{i.i.d.}}{\sim}
    p_Y(\cdot\mid x,\theta^\star),
\]
which, as usual, we denote as $\widetilde{D}^B_t$.
Define
\[
    \overline R_{t,a}^B
    =
    \frac1\tau
    \sum_{i=1}^\tau
    R(\widetilde Y_{t,a}^{B,(i)}),
    \qquad
    \widehat A_t
    \in
    \arg\max_{a\in[K]}\overline R_{t,a}^B.
\]

For IRTS-A, $B_t=\widehat A_t$ by construction. For IRTS-C,
\[
    B_t
    \in
    \arg\max_{a\in[K]}
    \E\!\left[
        R(Y_{t,a})
        \,\middle|\,
        \mathcal H_t=h,X_t=x,\widetilde D_t^B
    \right].
\]
Since $\widehat A_t$ is measurable with respect to
$\widetilde D_t^B$, conditional optimality of $B_t$ gives
\begin{align*}
    &\E\!\left[
        R(Y_{t,B_t})
        \,\middle|\,
        \mathcal H_t=h,X_t=x,\widetilde D_t^B
    \right]\\
    &\qquad\geq
    \E\!\left[
        R(Y_{t,\widehat A_t})
        \,\middle|\,
        \mathcal H_t=h,X_t=x,\widetilde D_t^B
    \right].
\end{align*}
Consequently, for IRTS-C,
\begin{align}
    &\E\!\left[
        \mu^\star(x;\theta^\star)
        -
        \mu_{B_t}(x;\theta^\star)
        \,\middle|\,
        \mathcal H_t=h,X_t=x
    \right]
    \notag\\
    &\qquad\leq
    \E\!\left[
        \mu^\star(x;\theta^\star)
        -
        \mu_{\widehat A_t}(x;\theta^\star)
        \,\middle|\,
        \mathcal H_t=h,X_t=x
    \right].
    \label{eq:context-bayes-dominance}
\end{align}
For IRTS-A, the two sides of
\eqref{eq:context-bayes-dominance} are equal.

It remains to bound the right-hand side. Fix $\theta$ and condition
further on $\theta^\star=\theta$. Let
\[
    a^\star(x,\theta)
    \in
    \arg\max_{a\in[K]}\mu_a(x;\theta),
    \qquad
    \xi_a
    =
    \overline R_{t,a}^B-\mu_a(x;\theta).
\]
Since $\widehat A_t$ maximises the empirical mean rewards,
\begin{align}
    \mu^\star(x;\theta)
    -
    \mu_{\widehat A_t}(x;\theta)
    &\leq
    \max_{a\in[K]}\xi_a
    -
    \xi_{a^\star(x,\theta)}.
    \label{eq:context-selection}
\end{align}
Conditional on
$(\mathcal H_t=h,X_t=x,\theta^\star=\theta)$,
the empirical means are unbiased and $a^\star(x,\theta)$ is
nonrandom. Hence
\[
    \E[
        \xi_{a^\star(x,\theta)}
        \mid
        \mathcal H_t=h,X_t=x,\theta^\star=\theta
    ]
    =0.
\]
Since the rewards lie in $[0,1]$, Hoeffding's lemma gives, for every
$\lambda>0$,
\[
    \E\!\left[
        e^{\lambda\xi_a}
        \,\middle|\,
        \mathcal H_t=h,X_t=x,\theta^\star=\theta
    \right]
    \leq
    \exp\!\left(\frac{\lambda^2}{8\tau}\right).
\]
Therefore,
\begin{align*}
    &\E\!\left[
        \max_{a\in[K]}\xi_a
        \,\middle|\,
        \mathcal H_t=h,X_t=x,\theta^\star=\theta
    \right]\\
    &\qquad\leq
    \frac{1}{\lambda}
    \log\left(
        \sum_{a=1}^K
        \E\!\left[
            e^{\lambda\xi_a}
            \,\middle|\,
            \mathcal H_t=h,X_t=x,\theta^\star=\theta
        \right]
    \right)\\
    &\qquad\leq
    \frac{\log K}{\lambda}
    +
    \frac{\lambda}{8\tau}.
\end{align*}
Choosing $\lambda=\sqrt{8\tau\log K}$ yields
\[
    \E\!\left[
        \mu^\star(x;\theta)
        -
        \mu_{\widehat A_t}(x;\theta)
        \,\middle|\,
        \mathcal H_t=h,X_t=x,\theta^\star=\theta
    \right]
    \leq
    \sqrt{\frac{\log K}{2\tau}}.
\]
This calculation requires independence across the $\tau$ sample
indices, but not independence across arms. Integrating over
$\theta^\star\mid\mathcal H_t=h,X_t=x$ and applying
\eqref{eq:context-bayes-dominance} proves
\eqref{eq:context-approximation} for both IRTS-A and IRTS-C.

Finally, combining \eqref{eq:context-regret-decomposition} and
\eqref{eq:context-tracking-bound} gives
\[
    \BR(T)
    \leq
    T\sqrt{\frac{\log K}{2\tau}}
    +
    \sqrt{
        \frac{KT}{2}
        I(\theta^\star;\mathcal H_{T+1})
    }.
\]
\end{proof}
\clearpage

\section{Implicit Thompson Sampling for Contextual  Bandits}\label{app:contextual_algorithm}
The contextual variants use the same shared-block construction. At round
\(t\), after observing \(X_t\), the learner generates \(\tau\) imagined
outcomes for every arm at that context. Each pair
\((X_t,a,\widetilde Y_{t,a}^{(i)})\) is appended to the common synthetic
dataset before the next outcome is drawn. Thus the entire block again
corresponds to one posterior draw of the environment. This is summarised
in Algorithm~\ref{alg:predictive_sampling_contextual}.

\begin{figure}[t]
\begin{minipage}{\textwidth}
\begin{algorithm}[H]
\caption{Contextual IRTS-\textcolor{red}{A}/\textcolor{blue}{C}}
\label{alg:predictive_sampling_contextual}
\begin{algorithmic}[1]
\REQUIRE Arms \([K]\), horizon \(T\), budget \(\tau\), mode
    \(M\in\{\textcolor{red}{A},\textcolor{blue}{C}\}\)
\FOR{\(t=1,\ldots,T\)}
    \STATE Observe \(X_t\); let \(\mathcal H_{t}\) be the observed history
    \STATE Initialise \(\widetilde D_t\leftarrow\varnothing\)
    \FOR{\(i=1,\ldots,\tau\)}
        \STATE Draw the joint outcome vector
        \STATE
        \(\widetilde Y_t^{(i)}
        \leftarrow
        \bigl(\widetilde Y_{t,a}^{(i)}\bigr)_{a\in[K]}
        \sim
        p_Y\!\left(
            \,\cdot\mid
            \mathcal H_{t},\widetilde D_t,X_t
        \right)
        \)
        \STATE
        \(\widetilde D_t\leftarrow
        \widetilde D_t\cup\{X_t,\widetilde Y_t^{(i)}\}\)
    \ENDFOR
    \FOR{\(a=1,\ldots,K\)}
        \STATE if \(M=\textcolor{red}{A}\):
        \red{\(\widehat\mu^A_{t,a}(X_t)\leftarrow
        \tau^{-1}\sum_{i=1}^\tau
        R(\widetilde Y_{t,a}^{(i)})\)}
        \STATE if \(M=\textcolor{blue}{C}\):
        \blue{\(\widehat\mu^C_{t,a}(X_t)\leftarrow
        \E[R(Y_{t,a})\mid
        \mathcal H_{t},\widetilde D_t,X_t]\)}
    \ENDFOR
    \STATE
    \(A_t\in\arg\max_{a\in[K]}\widehat\mu^M_{t,a}(X_t)\)
    \STATE Play \(A_t\) and observe \(Y_{t,A_t}\)
\ENDFOR
\end{algorithmic}
\end{algorithm}
\end{minipage}
\end{figure}

\section{Additional Experimental Details}\label{app:further_results}

\subsection{Analytic results}
\label{app:experiments-analytic}
For the analytic settings, where the agents have conjugate Bayesian distributions, we consider four bandit settings: Bernoulli, Gaussian, Mismatch, and Contextual.

\subsubsection{Bandit instances.}
\textbf{Bernoulli.}
\emph{Environment.} Each arm $a$ has a mean reward drawn independently from $\mu_a \sim \mathrm{Beta}(1,1)$, with Bernoulli rewards:
\[
  Y_{t,a}\mid\mu_a\sim\mathrm{Bernoulli}(\mu_a).
\]
\emph{Predictive model.} The agent uses the correctly-specified model: a $\mathrm{Beta}(1,1)$ prior with Bernoulli likelihood. The posterior before round \(t\) is \(p(\mu_a\mid\mathcal H_{t})=\mathrm{Beta}(1+n_a^+,1+n_a^-)\), where $n_a^+$ and $n_a^-$ denote the number of successes and failures for arm $a$.

\textbf{Gaussian.}
\emph{Environment.} Each arm $a$ has a mean reward drawn independently from $\mu_a \sim \mathcal{N}(0,1)$, with Gaussian rewards:
\[
  Y_{t,a}\mid\mu_a\sim\mathcal{N}(\mu_a,1).
\]
\emph{Predictive model.} The agent uses the correctly-specified model: a $\mathcal{N}(0,1)$ prior with Gaussian likelihood. After $n_a$ observations with sample mean \(\overline Y_a\), the posterior is
\[
  p(\mu_a \mid \mathcal H_{t}) = \mathcal{N}\!\left(\frac{n_a \overline Y_a}{1 + n_a},\; \frac{1}{1 + n_a}\right).
\]

\textbf{Mismatch.}
\emph{Environment.} Identical to the Bernoulli setting: $\mu_a \sim \mathrm{Beta}(1,1)$ with \(Y_{t,a}\mid\mu_a\sim\mathrm{Bernoulli}(\mu_a)\).

\emph{Predictive model.} The agent uses a \emph{misspecified} model: the Gaussian model from the Gaussian setting above, despite the true rewards being Bernoulli. This setting allows us to assess algorithmic robustness to model misspecification.

\textbf{Contextual.}
\emph{Environment.} A Bayesian linear contextual bandit. Each arm $a$ has an unknown weight vector $\theta_a \sim \mathcal{N}(\mathbf{0}, I_5)$ and scalar bias $\theta^{(0)}_a \sim \mathcal{N}(0,1)$. At each step $t$, the agent observes a context \(X_t\sim\mathcal{N}(\mathbf{0},I_5)\) and receives reward
\[
  Y_{t,a}\mid X_t,\theta_a,\theta^{(0)}_a
  \sim
  \mathcal{N}\!\left(\theta_a^\top X_t+\theta^{(0)}_a,1\right).
\]
\emph{Predictive model.} The agent uses the correctly-specified Bayesian linear model: independent $\mathcal{N}(\mathbf{0}, I_5)$ priors on each $\theta_a$, $\mathcal{N}(0,1)$ priors on each $\theta^{(0)}_a$, and likelihood
\[
  p_{Y_a}(Y_{t,a}\mid X_t,\theta_a,\theta^{(0)}_a)
  = \mathcal{N}\!\left(\theta_a^\top X_t + \theta^{(0)}_a,\; 1\right).
\]

\subsubsection{Methods}

We evaluate IRTS-A and IRTS-C for $\tau \in \{1, 5, 10\}$ across all four settings, alongside two baselines: Greedy and Thompson Sampling. We run each algorithm for 1 million time steps across 100 seeds.

\textbf{Greedy.} Selects the arm with the highest posterior predictive mean. In non-contextual settings (Bernoulli, Gaussian, Mismatch), \(A_t=\arg\max_a\E[\mu_a\mid\mathcal H_{t}]\); in the contextual setting, the mean is additionally conditioned on the current context, \(A_t=\arg\max_a\E[\theta_a^\top X_t+\theta_a^{(0)}\mid\mathcal H_{t},X_t]\).

\textbf{Thompson Sampling (TS).} Selects the arm with the highest value under a posterior sample. In non-contextual settings, \(A_t=\arg\max_a\widetilde\mu_a\), where \(\widetilde\mu_a\sim p(\mu_a\mid\mathcal H_{t})\); in the contextual setting, \(A_t=\arg\max_a(\widetilde\theta_a^\top X_t+\widetilde\theta_a^{(0)})\), where \((\widetilde\theta_a,\widetilde\theta_a^{(0)})\sim p(\theta_a,\theta_a^{(0)}\mid\mathcal H_{t})\). Note that in the Contextual setting, this is equivalent to Linear TS \citep{agrawal2013linearthompson}, the method used as a baseline in the TabPFN experiments (Section \ref{app:experiments-tabpfn}).

\subsubsection{Results}
We provide the average regret and standard error across our experiments in Table \ref{tab:bayesian}.

\begin{table}
\centering
\caption{Average regret and standard error in the mean after 1 million time steps across $100$ Bayesian bandit seeds. We bold methods whose mean regret is within one standard error of the lowest mean regret, using the standard error of the method attaining that minimum. p\label{tab:bayesian}}
\begin{tabular}{l cccc}
\toprule
Method & Bernoulli & Gaussian & Mismatch & Contextual \\
\midrule
TS & $\mathbf{60.8 \pm 7.4}$ & $\mathbf{118 \pm 11}$ & $\mathbf{275 \pm 18}$ & $305.2 \pm 4.5$ \\
Greedy & $46644 \pm 8146$ & $234083 \pm 42911$ & $224713 \pm 22353$ & $15986 \pm 3713$ \\
IRTS-A, $\tau=1$ & $177462 \pm 12302$ & $352464 \pm 9523$ & $250480 \pm 8091$ & $220401 \pm 2991$ \\
IRTS-A, $\tau=5$ & $57116 \pm 3273$ & $97678 \pm 5553$ & $158211 \pm 4519$ & $49866 \pm 1064$ \\
IRTS-A, $\tau=10$ & $29688 \pm 2011$ & $51843 \pm 4251$ & $110666 \pm 2950$ & $25554 \pm 584$ \\
IRTS-C, $\tau=1$ & $23406 \pm 5794$ & $6059 \pm 2867$ & $539 \pm 287$ & $\mathbf{201.9 \pm 3.5}$ \\
IRTS-C, $\tau=5$ & $5058 \pm 1693$ & $3152 \pm 2370$ & $324 \pm 212$ & $212.3 \pm 3.0$ \\
IRTS-C, $\tau=10$ & $1805 \pm 1140$ & $616 \pm 388$ & $337 \pm 199$ & $226.6 \pm 3.3$ \\
\bottomrule
\end{tabular}
\end{table}

\rev{\subsubsection{Greedy action frequency analysis}}
\label{app:frequency}

\rev{To examine the relative exploration of IRTS variants and TS in terms of greedy action selection, we measured how often each algorithm selected an arm maximising its posterior mean reward over the first 500 rounds of the Gaussian linear bandit. Exact TS selected a greedy arm in $85.80 \pm 0.26$\% of rounds. Table~\ref{tab:greedy-frequency} reports the percentage frequency of greedy actions, with accompanying standard errors, and in brackets the difference with respect to exact TS.
\begin{table}[ht]
    \centering
    \begin{tabular}{lrrr}
        \toprule
        & $\tau = 1$ & $\tau = 5$ & $\tau = 10$ \\
        \midrule
        IRTS-A & $70.68 \pm 0.45$ ($-15.12$)
               & $80.19 \pm 0.37$ ($-5.60$)
               & $82.24 \pm 0.33$ ($-3.56$) \\
        IRTS-C & $91.49 \pm 0.14$ ($+5.70$)
               & $88.40 \pm 0.23$ ($+2.60$)
               & $87.33 \pm 0.21$ ($+1.53$) \\
        \bottomrule
    \end{tabular}
    \caption{Frequency of greedy actions (\%) over the first 500 rounds of the Gaussian linear bandit. Entries report means and standard errors, with differences from exact TS in percentage points in parentheses.}
    \label{tab:greedy-frequency}
\end{table}
Across all three budgets, IRTS-A selected the greedy arm less often than exact TS and IRTS-C selected it more often. Both gaps narrowed as $\tau$ increased. This supports the heuristic that IRTS-A tends to explore more than TS and IRTS-C less in the Gaussian linear bandit setting.}

\subsection{TabPFN}\label{app:experiments-tabpfn}
For the TabPFN experiments, we use \texttt{TabPFN v2.6} \citep{tabpfn}, licensed under 
the Prior Labs License (Apache 2.0 with additional attribution requirement; 
\url{https://github.com/PriorLabs/TabPFN}).

\paragraph{TabPFN joint and independent action sampling.}
\label{app:sampling-details}As part of Algorithm \ref{alg:predictive_sampling}, we require an autoregressive predictive sample sampled from the joint over actions $\widetilde Y^{(i)}_{t}\sim p_Y \left(\cdot\mid\mathcal{H}_t,\widetilde{D}_t\right)$, which is a vector of size $K$. However, TabPFN v2.6 does not natively provide the option to sample a joint vector, and multivariate outputs are processed independently across the output dimension.
Hence, we construct a joint sample in the following way sequentially for each index $i\in{1,\cdots,\tau}$.
First, we randomly order the actions. Without loss of generality, denote this ordering as $a_1,\cdots a_K$.
Then, we sample a value for $Y_{t,a_1}$ with $\mathcal{H}_t,\widetilde{D}_t$ in the context, and append $(a_1, Y_{t,a_1})$ to $\widetilde{D}_t$.
We then sample $Y_{t,a_2}$ with $\mathcal{H}_t,\widetilde{D}_t$ in the context, and append $(a_2, Y_{t,a_2})$ to $\widetilde{D}_t$.
This is done iteratively, until we have exhausted all $K$ actions and produced an joint outcome vector.
We refer to this scheme as `joint-action sampling'.

On the other hand, an alternative sampling scheme is to independently construct samples for each action.
That is, for each action pass $\tau$ autoregressively generated samples conditioned only on that one action's imagined rewards.
This would be equivalent to a joint sample in the case where the arms are independent, and we therefore refer to it as `independent-action sampling'.

\subsubsection{Wheel bandit}

The Wheel bandit is a bandit task introduced in \citet{riquelme2018banditshowdown} to address the issue that some bandit tasks derived from real data do not require algorithms to carry out sophisticated or thorough exploration to be successful.
In this task, the context $X$ is sampled uniformly from the unit disk.
A parameter $\delta\in(0,1)$ 
divides the context space into a central and an outer region. 
For $\|X\|\leq \delta$, action $1$ is optimal, with
\(
R_1 \sim \mathcal N(1.2,0.01^2),
\)
while actions $a\in\{2,3,4,5\}$ yield
\(
R_a \sim \mathcal N(1.0,0.01^2).
\)

\begin{figure}
    \centering
    \includegraphics[width=0.5\linewidth]{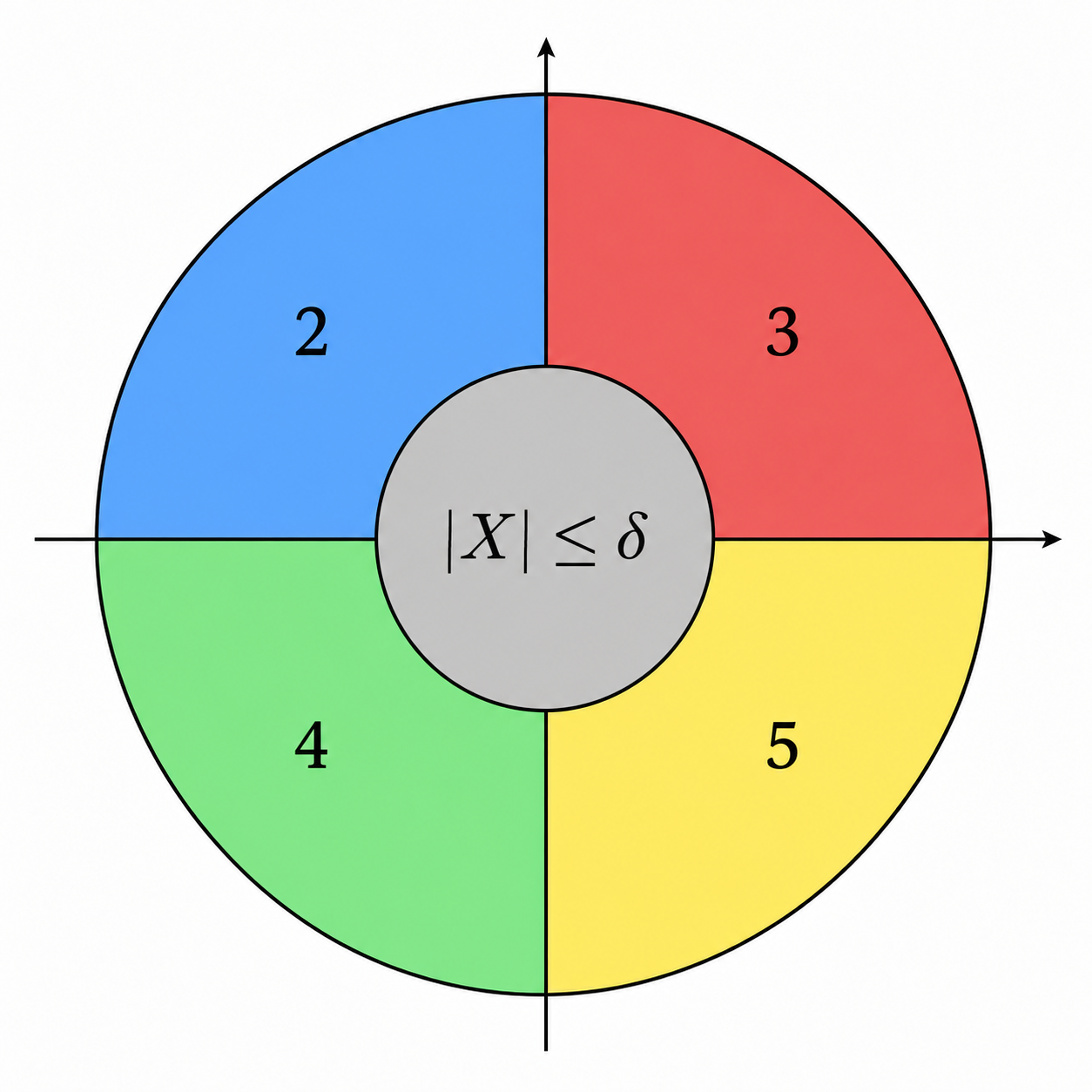}
    \caption{Visual representation of the wheel bandit. In the numbered regions, the corresponding-number action is optimal. In the middle grey disk, action $1$ is optimal. We use $\delta=0.5$.}
    \label{fig:wheel_bandit}
\end{figure}

For $\|X\|>\delta$, the optimal action among
$\{2,3,4,5\}$ depends on the quadrant containing $X$. The corresponding
optimal action yields
\(
R_a \sim \mathcal N(50,0.01^2),
\)
while the remaining three outer actions yield
\(
R_a \sim \mathcal N(1.0,0.01^2).
\)
Action $1$ continues to yield
\(
R_1 \sim \mathcal N(1.2,0.01^2).
\)
Thus, action $R_1$ can be interpreted as a `safe' action, but an agent with strong exploration capabilities should be able to determine that the other actions can be highly rewarding in their corresponding regions.
Larger values of $\delta$ make the high-reward outer region rarer
and the exploration problem more difficult.
We use $\delta=0.5$ as a default.
A visual representation of the wheel bandit is provided in Fig.~\ref{fig:wheel_bandit}.

\subsubsection{Methods}

The non-IRTS baselines we evaluate are the following:
\begin{itemize}
    \item \textbf{Greedy. } We select the action with the highest TabPFN predictive mean.
    \item \textbf{Linear TS. } maintains a per-action Gaussian posterior over a linear reward model; the model is linear in the $x$ and $y$ co-ordinates.
    We employ an independent Gaussian prior with mean zero and unit standard deviation and an observation noise with standard deviation of of $0.01$, matching the ground-truth environment reward generation noise.
    As discussed in the main text, the linear model is not sufficiently expressive to accurately model the non-linear underlying reward function.
    \item \textbf{IRTS. } We apply both IRTS with $\tau=1$ and the joint-action sampling scheme.
    \item \rev{\textbf{PFN-TS. }We evaluate our independent implementation of the algorithm as described in \citet{tan2026pfnts}, with disjoint encoding and TabPFN 2.6 as the backbone PFN.}
\end{itemize}

\subsubsection{Wheel Bandit Results}

\begin{figure}
    \centering
    \includegraphics[width=0.8\linewidth]{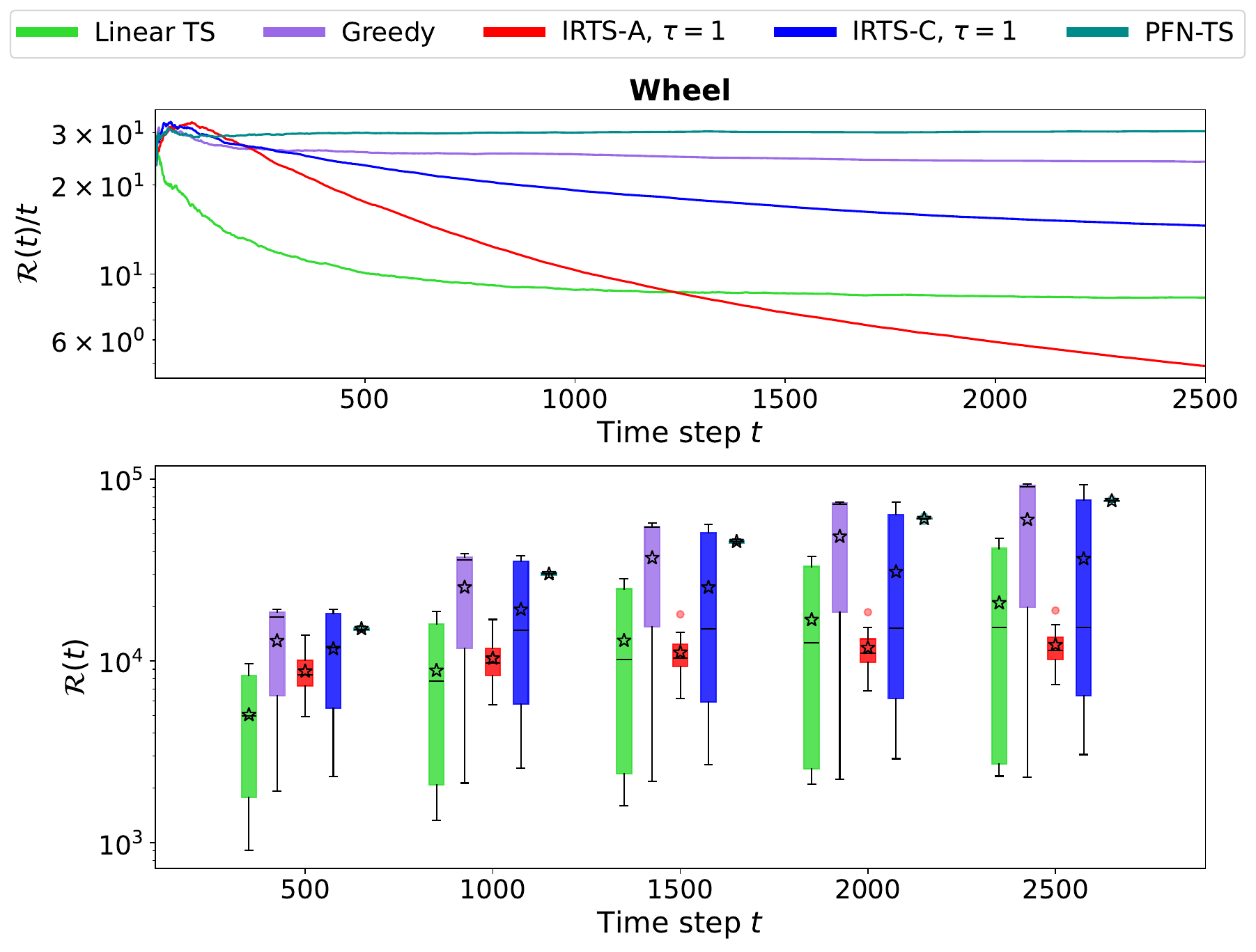}
    \caption{Average-regret-so-far \(\BR(t)/t\) (top) and cumulative-regret box plots (bottom, with means marked by \(\star\)) for the Wheel bandit task. Results use 10 runs over \(T=2500\) steps, with \(\tau=1\) for both IRTS variants. \rev{PFN-TS uses disjoint encoding and a TabPFN v2.6 backbone.}}
    \label{fig:wheel_bandit-curves}
\end{figure}

We provide the average regret and standard error across experiments originally presented in the main text's Fig. \ref{fig:wheel_movielens_openml}. The time horizon is $T=2500$ steps and reuslts are averaged over 10 seeds. The numeric mean and standard errors are presented in Table \ref{tab:wheel_results}, and the regret curves and distributions during learning are shown in Fig.~\ref{fig:wheel_bandit-curves}.

\begin{table}
\caption{Average cumulative regret and standard error of the mean on the Wheel bandit task after 2500 time steps across $10$ bandit seeds. IRTS variants use $\tau=1$. \rev{PFN-TS uses disjoint encoding.} We bold methods whose mean regret is within one standard error of the lowest mean regret, using the standard error of the method attaining that minimum.}
\label{tab:wheel_results}
\resizebox{\linewidth}{!}{%
\begin{tabular}{lccccc}
\toprule
Experiment & Linear TS & Greedy & IRTS-A & IRTS-C & PFN-TS \\
\midrule
Wheel
& $20831 \pm 6360$
& $59939 \pm 13312$
& $\mathbf{12243 \pm 1053}$
& $36434 \pm 12379$
& $75991 \pm 257$ \\
\bottomrule
\end{tabular}%
}
\end{table}

\subsubsection{Movielens}

On this task, we evaluated IRTS-A and IRTS-C algorithms with $\tau=1$. We consider the standard greedy algorithm and linear thompson sampling (Linear TS) \cite{agrawal2013linearthompson} as baselines.
We evaluate on a semi-synthetic contextual bandit derived from the MovieLens 100k-ratings dataset \citep{nie2024evolve}.
At each step, the agent is presented with \(K=10\) candidate movies and a user context, and must select one to recommend.
The context is a 5-dimensional numeric feature vector obtained from a rank $k=5$ SVD decomposition of the user-movie rating matrix (i.e. the latent user embedding).
Each movie is similarly represented by its 5-dimensional item embedding.

All experiments in the main text run for $T=1500$ steps and are averaged over 10 random seeds.

We consider two variants of the reward signal:
\begin{itemize}
    \item \textbf{Deterministic.} The reward is the raw 1-5 star rating predicted by the low-rank factorisation, treated as a continuous signal (identity conversion). TabPFN is instantiated as a \emph{regressor} (\texttt{TabPFNRegressor}).
    \item \textbf{Stochastic.} The continuous rating is converted to a binary Bernoulli reward by treating the normalised rating $r/5$ as a success probability and drawing a Bernoulli sample (proportional conversion). TabPFN is instantiated as a \emph{classifier} (\texttt{TabPFNClassifier}).
\end{itemize}

\subsubsection{Methods}

\begin{itemize}
    \item \textbf{Greedy. } We select the action with the highest TabPFN predictive mean.
    \item \textbf{Linear TS. } maintains a per-action Gaussian posterior over a linear reward model.
The model uses a 5-dimensional context (matching the rank-$5$ SVD features), Gaussian prior with mean $\mu_0=0$ and variance $\sigma_0^2=1$ on all weight components (including the intercept), and observation noise $\sigma_r^2 \in \{0.01, 0.1, 1\}$ is selected to be the best-performing value. We also report results for an untuned TS with default parameter, $\sigma_r^2=1$.
As discussed in the main text (Section \ref{sec:experiments-tabpfn}), the semi-synthetic data-generation process is well-aligned with the Linear TS model assumptions, making it a particularly strong baseline for this task.
\item \textbf{IRTS. }We apply both IRTS with $\tau=1$ for the full horizon in the main text of $T=1500$ and $\tau={1,5,10}$ for a shorter time horizon of $T=1000$. For these experiments, we employ the independent-action sampling scheme.
\item \rev{\textbf{PFN-TS. }We evaluate our independent implementation of the algorithm as described in \citet{tan2026pfnts}, with disjoint encoding and TabPFN 2.6 as the backbone PFN.}
\end{itemize}

\subsubsection{Movielens Results}
We provide the average regret and standard error across our TabPFN experiments presented in the main text in Table \ref{tab:bayesian}.

\begin{table}
\caption{Average regret and standard error in the mean on Movielens bandit task after 1500 time steps across $10$ bandit seeds. We bold methods whose mean regret is within one standard error of the lowest mean regret, using the standard error of the method attaining that minimum.}
\label{tab:movielens_results}
\resizebox{\linewidth}{!}{%
\begin{tabular}{lcccccc}
\toprule
Experiment & Linear TS (untuned) & Linear TS
& Greedy & IRTS-A & IRTS-C & PFN-TS \\
\midrule
Deterministic
& $1922 \pm 110$
& $918 \pm 69$
& $1148 \pm 169$
& $735 \pm 22$
& $\mathbf{672 \pm 14}$
& $3480 \pm 11$ \\
Stochastic
& $476.4 \pm 8.9$
& $\mathbf{159 \pm 15}$
& $235 \pm 14$
& $306.8 \pm 4.9$
& $201.3 \pm 6.5$
& $610.3 \pm 5.0$ \\
\bottomrule
\end{tabular}%
}
\end{table}



\begin{figure}
    \centering
    \includegraphics[width=\linewidth]{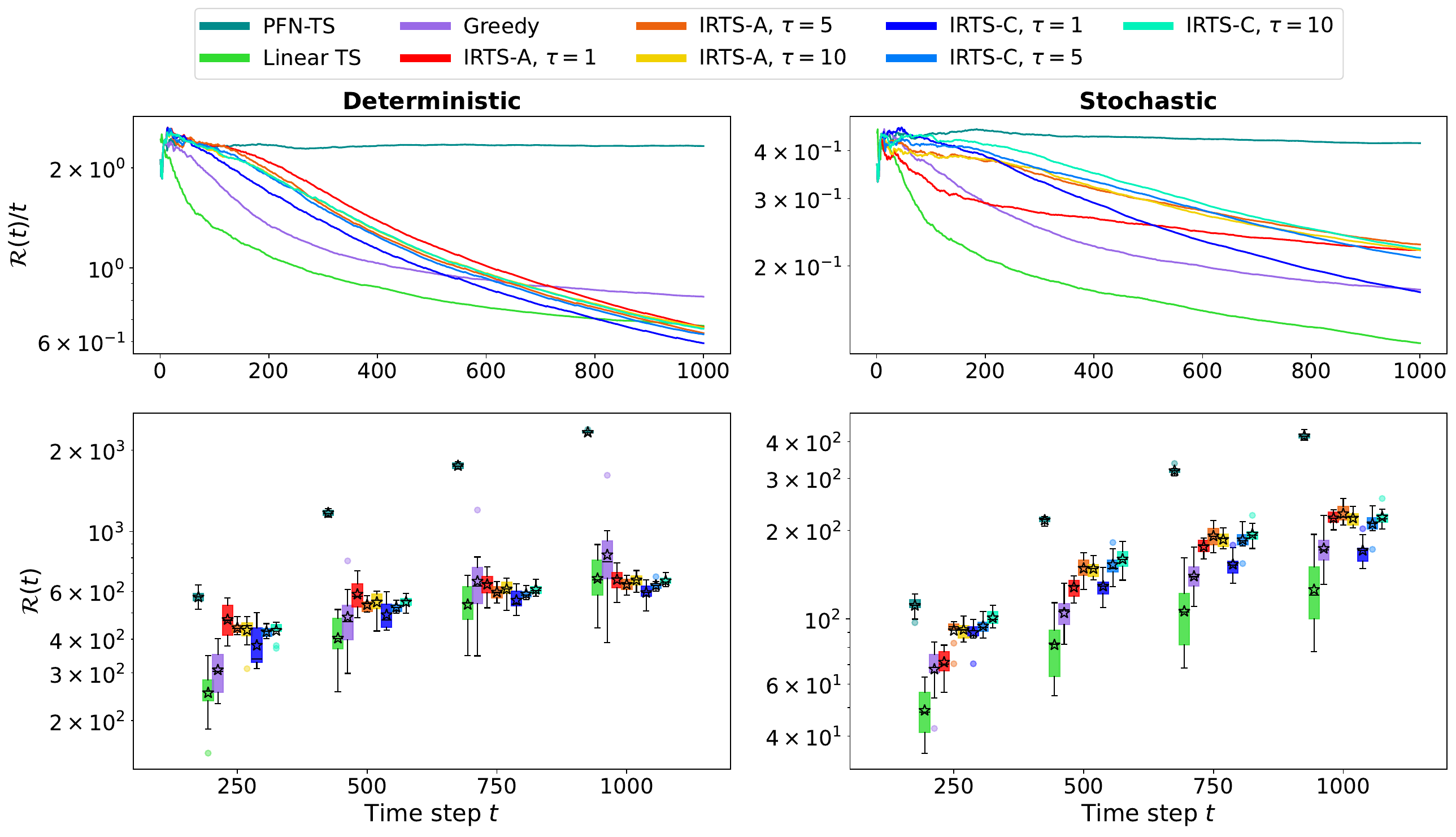}
    \caption{Average-regret-so-far \(\BR(t)/t\) (top row) and corresponding box-plots (bottom row, with mean regrets displayed with a star \(\star\) symbol) for the MovieLens experiments with TabPFN across all values of \(\tau\in\{1,5,10\}\) (10 runs, \(T=1000\) steps).
    Left and right columns show the Deterministic and Stochastic variants respectively. Compared with the main-text results (Figure \ref{fig:wheel_movielens_openml}, $T=1500$), IRTS-C remains competitive with tuned Linear TS across all $\tau$, while IRTS-A degrades in the Stochastic setting for all $\tau$. \rev{PFN-TS uses disjoint encoding.}
    }
    \label{fig:tabpfn1000}
\end{figure}

We additionally report results at $T=1000$ steps for all $\tau \in \{1, 5, 10\}$ in Figure \ref{fig:tabpfn1000}, which corroborates the findings above and shows that the relative ordering of methods is stable across the full range of $\tau$ values.

\subsubsection{OpenML}

We evaluate Greedy, LinTS, IRTS-A, IRTS-C \rev{and PFN-TS} on contextual bandit environments derived from eight supervised learning classification OpenML datasets.
For each dataset, we use the features of the data samples as the context. The reward then depends on the action taken. Each dataset has number of actions corresponding to number of classes, and if the bandit takes the action corresponding to the correct class it sees a reward of $1$ with probability 0.75, and otherwise sees a reward of $0$. On the other hand, if the action is incorrect, the reward is $1$ with probability $0.25$ and $0$ otherwise.
The stochasticity was introduced to align the supervised learning task slightly towards more classic bandit tasks, where stochasticity in the reward is a key challenge that needs to be accounted for.

\subsubsection{Methods}

\begin{itemize}
    \item \textbf{Greedy. } We select the action with the highest TabPFN predictive mean.
    \item \textbf{Linear TS. } maintains a per-action Gaussian posterior over a linear reward model; the model is linear in the data features. We employ an independent Gaussian prior with mean zero and unit standard deviation and an observation noise with standard deviation of of $0.43\approx\sqrt{0.75\times0.25}$, matching the ground-truth environment reward generation noise from the Bernoulli reward random variable.
    \item \textbf{IRTS. }We evaluate both IRTS variants with $\tau=1$ under the join-action sampling scheme.
    \item \rev{\textbf{PFN-TS. }We evaluate our independent implementation of the algorithm as described in \citet{tan2026pfnts}, with disjoint encoding and TabPFN 2.6 as the backbone PFN.}
\end{itemize}

\subsubsection{OpenML Results}

\begin{figure}
    \centering
    \includegraphics[width=0.99\linewidth]{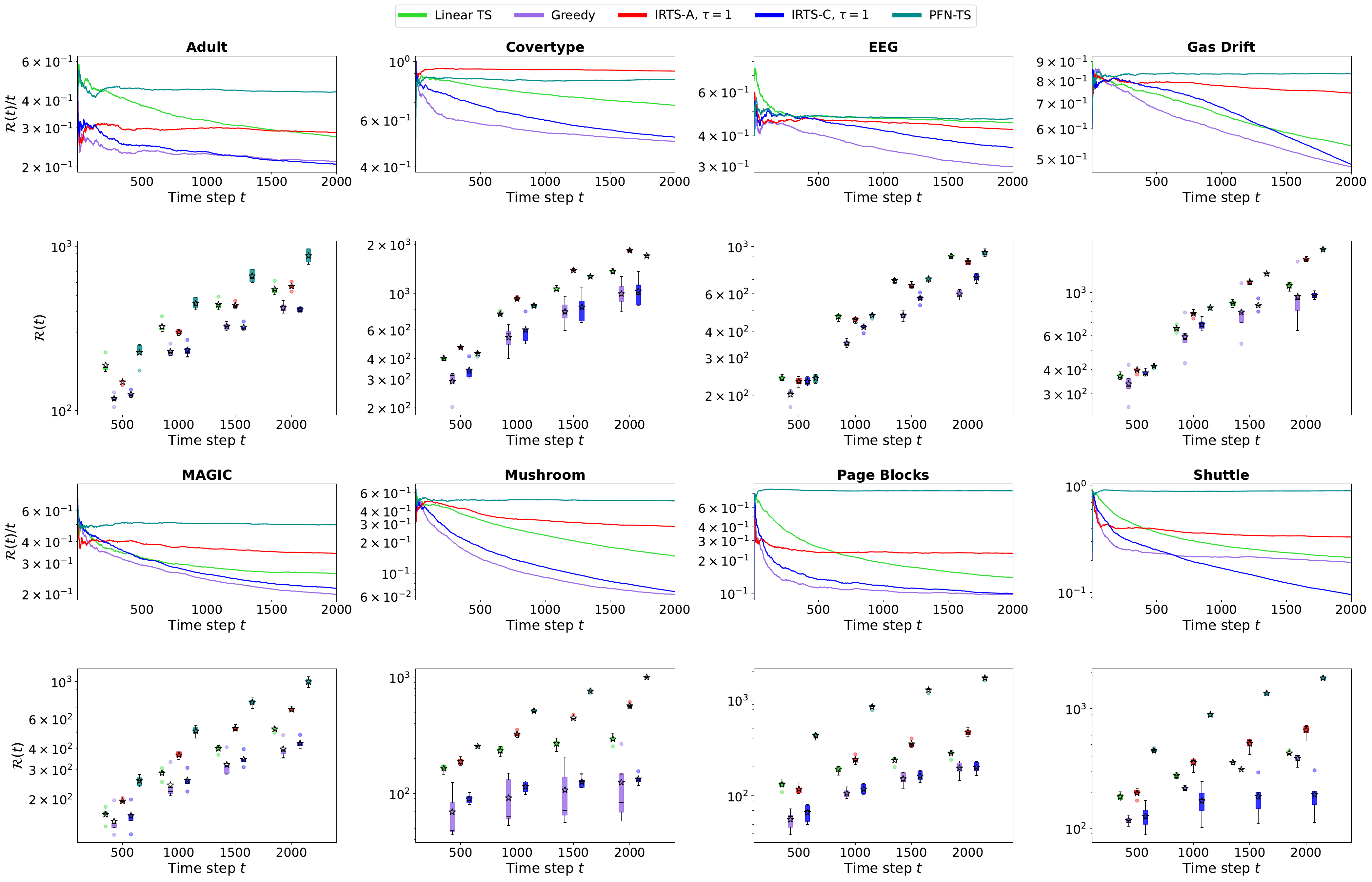}
    \caption{Average-regret-so-far \(\BR(t)/t\) and cumulative-regret box plots for the eight OpenML bandit tasks, with curves above the corresponding box plots and means marked by \(\star\). Results use 5 runs per task over \(T=2000\) steps, with \(\tau=1\) for both IRTS variants. \rev{We use disjoint encoding for PFN-TS.}}
    \label{fig:openml-regret-curves}
\end{figure}

We report results across 5 seeds per task for eight datasets with time horizons of $T=2000$. In Fig. \ref{fig:openml-regret-curves} we report the individual regret curves throughout training for each task and the final cumulative regret and standard error is summarised

\begin{table}
\caption{Average cumulative regret and standard error of the mean on the OpenML bandit tasks after 2000 time steps across $5$ bandit seeds per task. IRTS variants use $\tau=1$. We bold methods whose mean regret is within one standard error of the lowest mean regret, using the standard error of the method attaining that minimum. \rev{PFN-TS uses disjoint encoding.}}
\label{tab:openml_results}
\centering
\begin{tabular}{lccccc}
\toprule
Experiment & Linear TS & Greedy & IRTS-A & IRTS-C & PFN-TS \\
\midrule
Adult
& $547 \pm 19$
& $422 \pm 14$
& $570 \pm 13$
& $\mathbf{411 \pm 6}$
& $874 \pm 39$ \\
Covertype
& $1364 \pm 21$
& $\mathbf{998 \pm 88}$
& $1837 \pm 14$
& $\mathbf{1036 \pm 97}$
& $1705 \pm 8$ \\
EEG
& $901 \pm 7$
& $\mathbf{598 \pm 12}$
& $847 \pm 11$
& $714 \pm 15$
& $936 \pm 14$ \\
Gas Drift
& $\mathbf{1085 \pm 21}$
& $\mathbf{954 \pm 135}$
& $1487 \pm 17$
& $\mathbf{968 \pm 17}$
& $1670 \pm 4$ \\
MAGIC
& $522 \pm 7$
& $\mathbf{396 \pm 22}$
& $682 \pm 8$
& $429 \pm 14$
& $997 \pm 26$ \\
Mushroom
& $293 \pm 12$
& $\mathbf{125 \pm 39}$
& $567 \pm 12$
& $\mathbf{133 \pm 6}$
& $999 \pm 4$ \\
Page Blocks
& $277 \pm 11$
& $\mathbf{195 \pm 15}$
& $461 \pm 18$
& $\mathbf{198 \pm 12}$
& $1701 \pm 28$ \\
Shuttle
& $425 \pm 6$
& $384 \pm 16$
& $664 \pm 36$
& $\mathbf{191 \pm 32}$
& $1802 \pm 27$ \\
\bottomrule
\end{tabular}%
\end{table}
\subsection{LLMs}
\subsubsection{LLM buttons-bandit experimental details}
\label{app:experiments-llms}

\paragraph{Bandit instance.}
The buttons bandit is a Bernoulli multi-armed bandit with \(K=5\) arms (``Buttons''), which was used as a bandit problem in \cite{krishnamurthy2024can}. Each instance is parameterised by a base success rate $p$ and a gap $\delta$: a single optimal arm, drawn uniformly at random per seed, has Bernoulli parameter $p+\delta/2$, while the remaining four sub-optimal arms share Bernoulli parameter $p-\delta/2$. We use $p=0.7$ and $\delta=0.2$ throughout, so that \(\Pr(Y_{t,A^\star}=1)=0.8\) and \(\Pr(Y_{t,a}=1)=0.6\) for each sub-optimal arm \(a\). Each run consists of $T=500$ interaction steps and we average over $10$ random seeds (each seed re-shuffles the index of the optimal arm).

\paragraph{Models.} We use three open-weight base language models, served 
through a \texttt{vLLM} \citep{vllm} (Apache 2.0) HTTP completions endpoint:
\begin{itemize}
    \item \texttt{mistralai/Mistral-7B-v0.1} \citep{mistral}, Apache 2.0 
          license (\url{https://huggingface.co/mistralai/Mistral-7B-v0.1});
    \item \texttt{Qwen/Qwen3-14B} \citep{qwen}, Apache 2.0 
          license (\url{https://huggingface.co/Qwen/Qwen3-14B});
    \item \texttt{meta-llama/Llama-3.1-8B} \citep{llama}, Llama 3.1 Community 
          License (\url{https://huggingface.co/meta-llama/Llama-3.1-8B}).
\end{itemize}

\paragraph{Predictive action-selection methods (greedy, IRTS-A, IRTS-C).}
For these three methods we use the LLM purely as an in-context predictor of the next outcome, and apply the action-selection rules of Section \ref{sec:methods}. The prompt is constructed as a plain transcript of actions and observed outcomes with no natural-language scaffolding; concretely, the prompt fed to the LLM at time $t$ to query action $a$ has the form
\begin{ttcolorbox}[\text{Predictive action-selection methods prompt}]
\begin{verbatim}
action = a_1 <reward>r_1</reward>
action = a_2 <reward>r_2</reward>
...
action = a_t <reward>r_t</reward>
action = a <reward>
\end{verbatim}
\end{ttcolorbox}
where each \(a_i\in\{0,1,2,3,4\}\) is the integer button index and each \(r_{i}\in\{0,1\}\) is the binary outcome observed previously. Here \(R(y)=y\), so the outcome and reward coincide. The model is queried with \texttt{max\_tokens=1} so that completions consist of a single token immediately after the open \texttt{<reward>} tag. From each completion we read out the top-\(K\) token logprobs and:
\begin{itemize}
    \item For the \emph{predictive mean} (used by greedy and by the conditional mean of IRTS-C), we extract the logprobs of the tokens ``0'' and ``1'', renormalise them to a Bernoulli distribution, and take its mean as \(\E[R(Y_{t,a})\mid\mathcal H_{t}]\).
    \item For \emph{imagined-reward sampling} (used by IRTS-A and IRTS-C), we read the sampled token directly and parse it as $0$ or $1$.
\end{itemize}
The buttons model factorises across arms, so the shared synthetic block of
Algorithm~\ref{alg:predictive_sampling} can be generated arm by arm, under the independent-action sampling scheme. For
each \(a\in[K]\), we generate \(\tau\) rewards autoregressively,
appending each sampled outcome to the prompt before drawing the next. The
three methods then differ only in how they aggregate the resulting rewards:
\begin{itemize}
    \item \textbf{Greedy} corresponds to \(\tau=0\): no imagined rewards are drawn, and the score for arm \(a\) is the predictive mean reward \(\E[R(Y_{t,a})\mid\mathcal H_{t}]\) read directly from the logprobs.
    \item \textbf{IRTS-A} ($\tau=1$): the score is the empirical mean reward of the imagined outcome(s); with $\tau=1$ this reduces to the reward of the single sampled outcome, recovering the TS-LLM scheme of \citet{sun2025tsllm} without temperature scheduling.
    \item \textbf{IRTS-C} ($\tau=1$): one imagined outcome is drawn and appended to the prompt, and the score is the conditional mean reward read from the logprobs of the resulting extended prompt.
\end{itemize}
The first \(K=5\) steps of every run are used to play each arm once (warm-up), so that every arm has at least one observation in the history before any LLM-based scoring is performed. Initial Bernoulli parameters and indexing of the optimal arm are determined by the seed.

\paragraph{Instruction baseline.}
The Instruction baseline asks the LLM to directly choose the next action, mirroring the prompting style used in \citet{song2025reward, nie2024evolve, lim2025textbandit, dueling}. We use the following prompt template:
\begin{ttcolorbox}[Instruction baseline prompt]
\begin{lstlisting}[
  breaklines=true,
  basicstyle=\ttfamily,
  columns=fullflexible,
  keepspaces=true,
  showstringspaces=false,
  language={},
  breakindent=0pt,
  breakautoindent=false,
]
You are interacting with a multi-armed bandit. Each arm yields a reward of 0 or 1. Choose the action you predict will yield the highest reward in the long run.
Available actions:
1. 0
2. 1
3. 2
4. 3
5. 4
Past history:
action = a_1 <reward>r_1</reward>
...
action = a_t <reward>r_t</reward>

Which action will you choose next? Respond with the action's name only.
\end{lstlisting}
\end{ttcolorbox}
Generation uses \texttt{max\_tokens=30} and we parse the response by (i) exact match to an action name, (ii) interpretation as a $1$-indexed integer, or (iii) a unique substring match against the action set. If the response cannot be parsed into a valid action, the prompt is re-issued with a fresh sampling seed, up to $5$ retries; if all retries fail, an action is chosen uniformly at random. As with the predictive methods, the first \(K\) steps play each arm once before any LLM call is made.

\paragraph{Inference setup.} All LLMs are served by a single \texttt{vLLM} instance per model on the cluster, queried over HTTP using the OpenAI-compatible \texttt{/v1/completions} endpoint. The predictive methods use \texttt{logprobs=1} (which, for the \texttt{vLLM} server we use, returns the most likely token together with its logprob and the logprob of the sampled token) and the Instruction baseline uses \texttt{logprobs=1} with \texttt{max\_tokens=30}. No temperature, top-$p$, or repetition-penalty scheduling is applied; all decoding parameters are left at their server defaults so that comparisons isolate the effect of the action-selection rule. Per-request seeds are drawn from a per-run \texttt{numpy} random generator so that runs are reproducible while individual LLM calls within a run are stochastic.

\subsubsection{LLM Results}

Table \ref{tab:llm_results} reports cumulative regret for the LLM experiments.

\begin{table}
\caption{Regret from the LLM Buttons Experiments. We bold those methods within standard error of the one with the lowest mean regret; reported uncertainties are standard errors.}
\label{tab:llm_results}
\centering
\begin{tabular}{l cccc}
\toprule
Method & Mistral 7B & Qwen 3 & LLaMA 3.1 8B \\
\midrule
Greedy & $28.3 \pm 7.1$ & $\mathbf{43 \pm 15}$ & $\mathbf{19.6 \pm 8.8}$ \\
Instruction & $83.2 \pm 1.1$ & $80.0 \pm 5.2$ & $83.68 \pm 0.86$ \\
IRTS-C & $\mathbf{23.8 \pm 3.0}$ & $\mathbf{36 \pm 12}$ & $\mathbf{22.6 \pm 8.8}$ \\
IRTS-A & $86.2 \pm 7.0$ & $86.4 \pm 7.5$ & $83.7 \pm 8.4$ \\
\bottomrule
\end{tabular}
\end{table}




\end{document}